\documentclass[11pt]{article}

\usepackage[preprint]{acl}

\usepackage{times}
\usepackage{latexsym}
\usepackage[T1]{fontenc}
\usepackage[utf8]{inputenc}
\usepackage{microtype}
\usepackage{graphicx}

\usepackage{amsmath}
\usepackage{amssymb}
\usepackage{booktabs}   %
\usepackage{multirow}
\usepackage{float}
\usepackage{xcolor}
\usepackage{xspace}

\DeclareMathOperator*{\argmax}{arg\,max}

\newcommand{\arap}{\textsc{aracd}\xspace}      

\title{Same Component, Different Role:
       Automatic Role-Aware Circuit Discovery}

\author{\textbf{Yousaf Raza}\textsuperscript{1}\qquad \textbf{Muhammad Umair Haider}\textsuperscript{1}\qquad \textbf{Hammad Rizwan}\textsuperscript{2} \\[2pt]
  \textbf{Hassan Sajjad}\textsuperscript{2}\qquad \textbf{A.B. Siddique}\textsuperscript{1} \\[4pt]
  \normalfont\normalsize\textsuperscript{1}Department of Computer Science, University of Kentucky, Lexington, KY, USA \\
  \normalfont\normalsize\textsuperscript{2}Faculty of Computer Science, Dalhousie University, Halifax, NS, Canada}

\hypersetup{pdftitle={Same Component, Different Role: Automatic Role-Aware Circuit Discovery},
  pdfauthor={Yousaf Raza, Muhammad Umair Haider, Hammad Rizwan, Hassan Sajjad, A.B. Siddique}}

\begin{document}
\maketitle

\begin{abstract}

Circuit discovery seeks sparse subcircuits that preserve a language model's behavior on a target task. Standard node and edge pruning learn one mask per component and apply it uniformly across token positions. As a result, components needed at only a few positions must be retained throughout the prompt, limiting sparsity. Existing position/role-aware methods instead rely on predefined token roles that must be specified before circuit discovery.
We introduce automated role-aware circuit discovery (\arap), a circuit discovery method that jointly learns token roles and role-specific masks in a single optimization. A learned router assigns tokens to latent roles using only the circuit discovery objective, without role annotations or a predefined schema. Across two language models and three tasks, \arap increases the token-weighted pruning rate over standard pruning by 9.6 percentage points for nodes and 2.8 points for edges on average, with lower KL divergence in 10 of 12 settings. It prunes more than a fixed equal-spacing baseline in 11 of 12 settings. On indirect object identification, \arap achieves pruning rates close to those of human-defined roles without role supervision. Our results show that learned roles concentrate circuit computation at a small set of task-relevant positions and improve localization without predefined roles.

\end{abstract}

\section{Introduction}
\label{sec:intro}

Large language models (LLMs) are widely used for diverse tasks such as code generation, question answering, and decision support. However, they remain error-prone, and their use in real-world applications can lead to unreliable or undesirable outcomes. Understanding what information these models rely on and how they process it is therefore important for diagnosing failures and assessing their reliability. Circuit discovery has emerged as a promising approach to this problem, aiming to identify a faithful, sparse subcircuit that closely approximates a model’s behavior on a given task and provides a focused set of components and connections for analysis.

Approaches to automated circuit discovery differ primarily in how they estimate and select the components responsible for a model's behavior. ACDC \citep{conmy2023towards} uses activation-patching interventions to iteratively evaluate and prune edges from the model’s computational graph. Edge Attribution Patching (EAP; \citealp{syed-etal-2024-attribution}) instead uses a first-order gradient approximation to estimate the effect of patching each edge, substantially reducing the computational cost of circuit discovery. 
Recent work formulates circuit discovery as a sparse-mask optimization problem in which learnable masks determine which components or connections to retain. These include multi-granular node pruning \citep{haider2026multigranular}, which learns masks over model components at different levels of granularity, and edge pruning \citep{bhaskar2024finding}, which directly optimizes masks over connections between components.

Node and edge pruning methods identify sparse circuits by removing parts of the model while preserving task performance. To test whether a node or edge is necessary, these methods replace its activation with the corresponding activation from a corrupted prompt. Existing methods typically learn a single mask for each node or edge and use the same mask at every token position in the prompt. \emph{This means that if a component is needed at only one or a few positions, it must still be kept at every position.} As a result, the recovered circuit can be larger than necessary. This shared masking also makes it difficult to tell which token positions actually require a component and whether different groups of tokens rely on different computations.

PEAP~\cite{haklay-etal-2025-position} takes a step toward position-level circuit discovery by extending EAP's first-order approximation to score edges separately across token spans. \emph{These spans are aligned using human-defined or LLM-generated role schemas.} While this enables position-sensitive attribution, mask-based methods such as node and edge pruning still require their own token-specific formulation. A further challenge is defining and applying the role schemas, which can require substantial human or LLM effort. These schemas also impose a human or LLM interpretation of token roles rather than optimizing the assignments for the circuit discovery task.

\begin{figure}[t]
    \centering
    \includegraphics[width=\columnwidth]{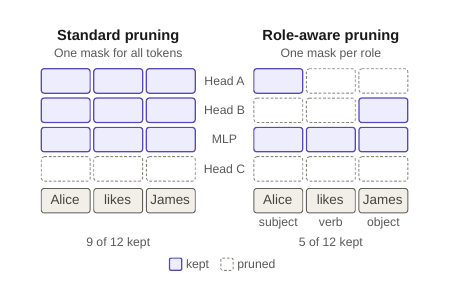}
    \caption{Illustrative masks for four components and three prompt tokens, grouped by subject, verb, and object roles. Standard mask-based circuit discovery shares each component's mask across all tokens; role-specific masks allow different decisions for different roles. The examples retain 9/12 and 5/12 component--token pairs, respectively. The role labels illustrate the concept; they are not supplied to the learned router.}
    \label{fig:teaser}
\end{figure}

To address these shortcomings, we introduce automated role-aware circuit discovery (\arap), which learns token roles and trains separate node or edge masks for each role. A human-defined role can group tokens by their function. For example, ``Alice'' in ``Alice likes James'' and ``Max'' in ``Today, Max likes Maurice'' are both subject names despite their different prompt token indices. Tokens assigned to a role share pruning masks, allowing a component to be retained for one role and pruned for other roles. An illustration of this is provided in Figure~\ref{fig:teaser}.

\arap learns token assignments through a router, a prediction network that takes each token's hidden representation as input and predicts its role. The router is trained jointly with the pruning masks. The router learns which tokens should share a role, while the masks determine which model components are retained for each role. The router and masks are optimized jointly for circuit sparsity, agreement with the full model's output logit distribution, and task performance. As a result, the token groups adapt directly to the circuit discovery objective without requiring token-level role annotations.

We evaluate our method for node and edge pruning across multiple models and tasks, including indirect object identification and gender pronoun prediction. Unlike approaches that rely on predefined human-labelled role schemas, \arap learns token roles directly from the circuit discovery objective. Across model and dataset combinations, it increases token-weighted pruning rates over standard pruning by 9.6 percentage points for nodes and 2.8 points for edges on average. It also prunes more than a fixed partition into equally spaced roles in 11 of 12 settings. On IOI, its pruning rates are close to those obtained with human-defined roles, without token-level role supervision or the effort of designing and applying a role schema.

Analysis of the learned roles reveals where the discovered circuits retain components. Across all 4 IOI node circuits, name tokens and the final token occupy only about $25\%$ of the prompt but account for $76$--$86\%$ of retained component--token pairs. Role-specific masks expose variation in retained structure across tokens that a single mask for the whole prompt cannot represent.

\section{Related Work}

\paragraph{Automated circuit discovery.}
Manual studies used causal interventions to identify circuits for indirect
object identification \citep{wang2023interpretability} and numerical comparison
\citep{hanna2023does}. ACDC \citep{conmy2023towards} automates discovery by
greedily removing edges whose ablation has little effect on model behavior.
Edge attribution patching (EAP; \citealp{syed-etal-2024-attribution}) estimates these
effects using gradients. EAP-IG \citep{hanna2024have} uses integrated gradients,
while RelP \citep{jafari2025relp} uses layer-wise relevance propagation.

\paragraph{Mask-based circuit discovery.}
Subnetwork probing \citep{cao-etal-2021-low} learns sparse masks over pretrained
model weights. Edge pruning \citep{bhaskar2024finding} optimizes edge masks to
balance circuit size and agreement with the full model. DiscoGP
\citep{yu-etal-2025-sheaf} jointly learns weight and edge masks, while
multi-granular node pruning \citep{haider2026multigranular} learns masks at
levels ranging from blocks to individual neurons. In standard node and edge
pruning, a component's mask is shared across all prompt tokens.

\paragraph{Token-specific circuits.}
\citet{haklay-etal-2025-position} extend EAP to score edges separately for each
prompt token and to include connections between tokens. Their dataset schemas
align spans with similar semantic functions across prompts of different
lengths. These schemas can be human-defined or LLM-generated, but
are fixed before circuit discovery. \arap applies token-specific circuit
discovery to mask-based node and edge pruning. It learns token assignments
jointly with the pruning masks, without token-level role labels.

\section{Automated Role-Aware Pruning}

\arap extends mask-based node and edge pruning with role-specific masks and a router that learns token assignments. The language model is kept frozen, with the masks and router as the only trainable components.

\subsection{Preliminaries: Node and Edge Pruning}

Node pruning \citep{haider2026multigranular} and edge pruning
\citep{bhaskar2024finding} learn a mask for each component
$c\in\mathcal{C}$. For node pruning, components are defined at different granularities, including attention and MLP blocks, individual attention heads, and MLP neurons. For edge pruning, components correspond to connections between these nodes. The learnable mask is shared across all prompt tokens. Clean and corrupted prompts are aligned token by token and have the same length, with the corruption changing task-relevant input tokens.
Each mask $m_c\in[0,1]$ interpolates the activation at prompt token index $t\in\{1,\ldots,T\}$:
\begin{equation}
h_c(t) = m_c\,h^{\text{clean}}_c(t) + (1-m_c)\,h^{\text{corrupted}}_c(t),
\label{eq:unified-mask}
\end{equation}
where $h^{\text{clean}}_c(t)$ comes from the current circuit on the clean prompt and $h^{\text{corrupted}}_c(t)$ from the corrupted
prompt. A mask value of $1$ retains the clean activation, while a value of $0$ replaces it with the corrupted activation. Node masks replace a component's output, while edge masks replace a sender node's contribution to a receiver node \citep{elhage2021mathematical}.

\paragraph{Training objective.}
We use the Hard Concrete relaxation and differentiable sparsity penalty
of \citet{haider2026multigranular}, following \citet{louizos2018learning}.
Our implementation binarizes sampled gates in the forward pass and uses
straight-through gradients. The relaxed gate's nonzero probability
$P(m_c>0)$ supplies the sparsity penalty. The
node-pruning objective combines faithfulness, task, and sparsity losses:
\begin{equation}
\begin{array}{@{}l@{\;}l@{}}
\mathcal{L}
&= \lambda_{\text{prune}}\,\mathcal{L}_{\text{sparsity}}\\
&\quad + (1-\lambda_{\text{prune}})\bigl(\mathcal{L}_{\text{faith}}+\mathcal{L}_{\text{task}}\bigr), \\[2pt]
\mathcal{L}_{\text{faith}}
&= \mathrm{KL}\bigl(p^{\text{full}}\,\big\|\,p^{\text{circuit}}\bigr), \\
\mathcal{L}_{\text{task}}
&= \max\bigl(0,\ \kappa-\Delta\bigr), \\
\mathcal{L}_{\text{sparsity}}
&= \mathrm{sparsity}(\mathbf{m}).
\end{array}
\label{eq:objective-base}
\end{equation}
where $p^{\text{full}}$ and $p^{\text{circuit}}$ are the full model's and circuit's next-token distributions at the answer position of a clean prompt. The circuit's correct-minus-distractor logit margin is $\Delta$, with target $\kappa$. The function $\mathrm{sparsity}(\mathbf{m})$ averages the relaxed gates'
expected $L_0$ contributions within component groups and combines them
with fixed weights. Appendix~\ref{app:hardconcrete} gives the formulation
and distinguishes the relaxation from the binary masks used in the circuit.

\subsection{Role-Specific Masks}

To allow tokens with different semantic functions to use different components,
we assign each token to one of $R$ available roles,
$r_t\in\{1,\dots,R\}$, and learn a mask $m_{c,r}$ for each component and role.
Tokens in the same role share masks:
\begin{equation}
\begin{split}
h_c(t) ={}& m_{c,r_t}\,h^{\text{clean}}_c(t)
+ \bigl(1-m_{c,r_t}\bigr)\,h^{\text{corrupted}}_c(t).
\end{split}
\label{eq:role-mask}
\end{equation}
A component can therefore be retained for one role and pruned for another.
With $R=1$, this reduces to the shared mask in
Eq.~\eqref{eq:unified-mask}. In edge pruning, query, MLP, and output masks
depend on the role; key and value masks are shared across roles.
Appendix~\ref{app:hardconcrete} describes the masks and the sparsity
penalty in detail.

\paragraph{Sparsity penalty.} Let $\mathbf{m}_r=(m_{c,r})_{c\in\mathcal C}$ be the
masks for role $r$ and $f_r$ the fraction of the $N$ non-padding tokens in a
batch assigned to it. We weight each role's sparsity penalty by its token
frequency, so unused roles contribute zero:
\begin{equation}
\mathcal{L}_{\text{sparsity}} = \sum_{r=1}^{R} f_r\,\mathrm{sparsity}(\mathbf{m}_r).
\label{eq:sparsity-role}
\end{equation}

\subsection{Learning Roles with a Router}
\label{subsec:arap}

\begin{figure}[t]
    \centering
    \includegraphics[width=\columnwidth,height=0.4\textheight,keepaspectratio]{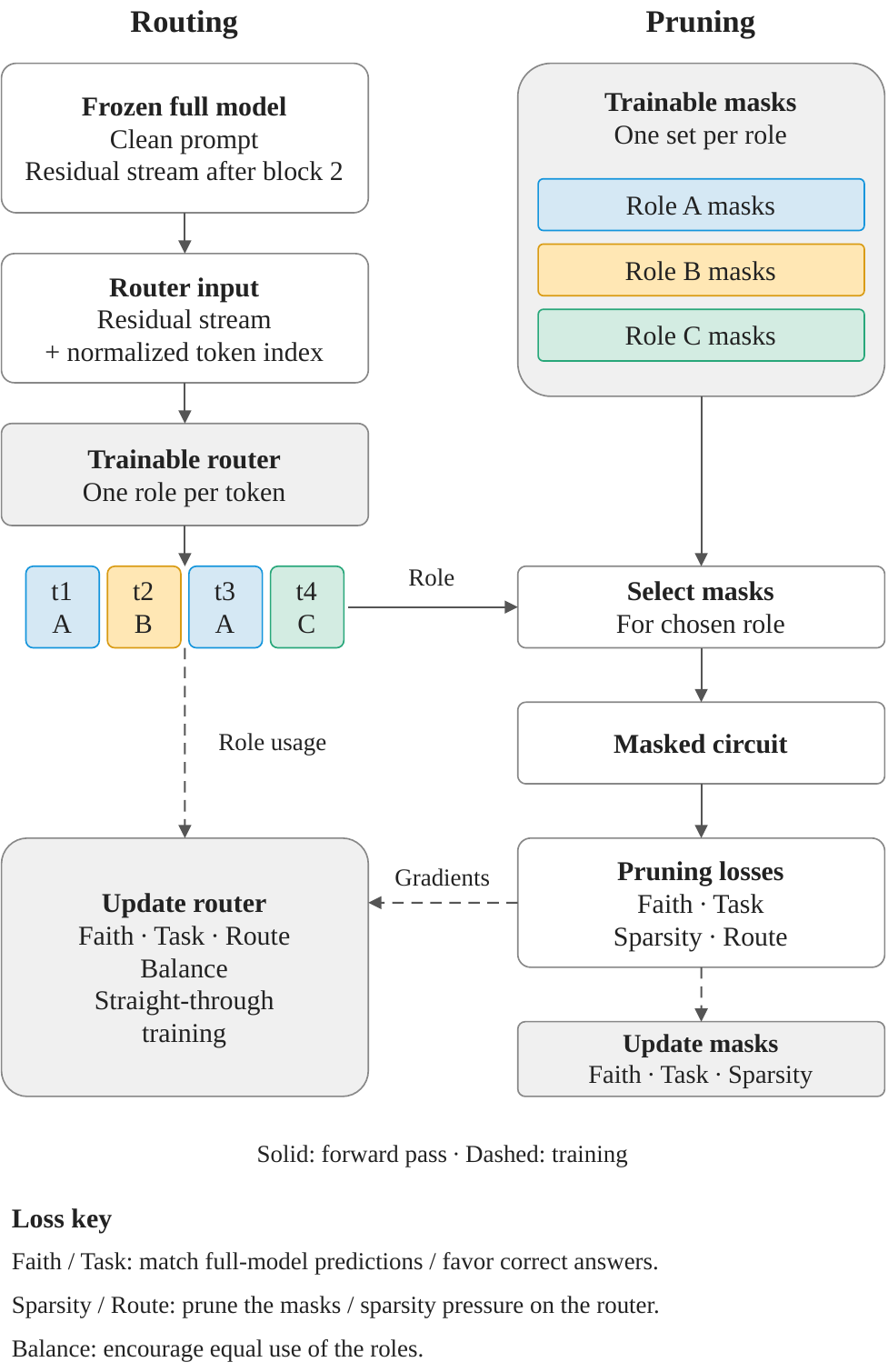}
    \caption{The router assigns each token to a role using its early-layer
    residual stream and normalized prompt token index. The selected role
    determines its pruning masks. Role scores include noise while the router
    is trained; assignments are deterministic after it is frozen.}
    \label{fig:router}
\end{figure}

The router learns role assignments jointly with the pruning masks.
Figure~\ref{fig:router} illustrates how it assigns a token to a role. 
For token $t$, the input is $[\mathbf h^{\mathrm{full}}_2(t);\pi_t]$.
Here $\mathbf h^{\mathrm{full}}_2(t)$ is the residual stream after the second
transformer block of the frozen full model on the clean prompt, and
$\pi_t=(t-1)/(T-1)$ is the normalized index in a $T$-token prompt. It ranges
from $0$ at the first token to $1$ at the last; for a one-token prompt we
set $\pi_t=0$. These router features are distinct from the patched
component activation $h_c(t)$.

From this input, the router produces a score for each of the \(R\) roles and assigns the token to the role with the highest noise-perturbed score during training:
\begin{equation}
\begin{gathered}
\mathbf{s}_t
=
W\,\mathrm{LN}\!\left([\mathbf h^{\mathrm{full}}_2(t);\pi_t]\right)+\mathbf{b},
\\
r_t
=
\arg\max_{r\in\{1,\ldots,R\}}
\left(s_{t,r}+\epsilon_{t,r}\right),
\end{gathered}
\label{eq:router}
\end{equation}
where $\mathrm{LN}$ denotes layer normalization \citep{ba2016layer}, and
$W$ and $\mathbf{b}$ are a learned linear readout.
During training, we add Gumbel noise
$\epsilon_{t,r}\sim\mathrm{Gumbel}(0,1)$ to the role scores to encourage
exploration among alternative role assignments. We train through the resulting
discrete assignment using the straight-through Gumbel-softmax estimator
\citep{bengio2013estimating,jang2017categorical,maddison2017concrete}.
The forward pass selects a single role, while the backward pass uses gradients
of
$\mathrm{softmax}\bigl((\mathbf s_t+\boldsymbol\epsilon_t)/\tau\bigr)$,
where $\tau$ controls the softness of the backward-pass probabilities. At inference time, the Gumbel noise is removed
and the router selects the highest-scoring role deterministically.
Appendix~\ref{app:router} gives the temperature schedule, its endpoints,
and the router training details.

\suppressfloats[t]

\paragraph{Separating pruning and routing.}
The token-weighted sparsity penalty in Eq.~\eqref{eq:sparsity-role} affects
both the masks, through $\mathrm{sparsity}(\mathbf{m}_r)$, and the router,
through $f_r$. Since mask optimization requires stronger sparsity pressure than role assignment,
we separate the two gradient paths:
\begin{equation}
\begin{aligned}
\mathcal{L}_{\text{prune}}
&= \lambda_{\text{prune}}
\sum_{r=1}^{R}
\mathrm{sg}(f_r)\,
\mathrm{sparsity}(\mathbf{m}_r),\\
\mathcal{L}_{\text{router}}
&= \lambda_{\text{router}}
\sum_{r=1}^{R}
f_r\,
\mathrm{sg}\!\left(\mathrm{sparsity}(\mathbf{m}_r)\right).
\end{aligned}
\label{eq:route}
\end{equation}
Here, $\mathrm{sg}(\cdot)$ denotes stop-gradient. We use
$0\leq\lambda_{\text{prune}}<1$ and
$\lambda_{\text{router}}<\lambda_{\text{prune}}$ in the main experiments. The first term updates
only the masks, while the second updates only the router. Appendix~\ref{app:routing-ablation}
ablates the routing weight and reports its effect on faithfulness and circuit sparsity.

\paragraph{Balancing role usage.}
To encourage the router to use a larger set of roles, we add a load-balancing
loss \citep{fedus2022switch} based on role utilization:
\begin{equation}
\mathcal{L}_{\text{bal}} = R\sum_{r=1}^{R} \mathrm{sg}(f_r)\;\bar{p}_r,
\label{eq:router-reg}
\end{equation}
where $f_r$ is the fraction of tokens assigned to role $r$, treated as a
constant, and $\bar{p}_r$ is the mean noise-free routing probability
$\mathrm{softmax}(\mathbf s_t)_r$ over the $N$ non-padding tokens. The weight on
$\mathcal{L}_{\text{bal}}$ controls role utilization: larger values encourage
more balanced use of the roles, while smaller values allow the router to
concentrate tokens in fewer roles and leave some roles unused.
Appendix~\ref{app:balance-ablation} reports experiments with
$\mathcal{L}_{\text{bal}}$ removed.

\paragraph{Training objective.}
For both node and edge pruning, the complete training objective of \arap is
\begin{equation}
\begin{split}
\mathcal{L} ={}& \mathcal{L}_{\text{prune}}
+ (1-\lambda_{\text{prune}})
\bigl(\mathcal{L}_{\text{faith}}+\mathcal{L}_{\text{task}}\bigr)\\
&+ \mathcal{L}_{\text{router}}
+ \beta(\rho)\,\mathcal{L}_{\text{bal}}.
\end{split}
\label{eq:objective-auto}
\end{equation}
Here, $\beta(\rho)$ is the linearly decreasing load-balancing weight,
and $\rho\in[0,1]$ measures progress through all training epochs. After a fixed fraction of training, we freeze the router and switch it to inference mode. The masks continue training with deterministic role assignments. The
router-freezing point differs between node and edge pruning; both use the
same balance-weight schedule for each model. Appendix~\ref{app:router}
defines this schedule and its behavior before and after freezing;
Appendix~\ref{app:hyper} lists the optimization settings.

\section{Experimental Setup}

\paragraph{Tasks and data.}
We evaluate on two Indirect Object Identification (IOI) variants,
IOI-ABBA and IOI-BABA, and on gender-pronoun prediction (GP). In IOI, the
model predicts the indirect object's name from a prompt containing two names. The variants
ABBA and BABA differ in whether the indirect object or subject appears first
\citep{haklay-etal-2025-position}. In GP, the model predicts \emph{he} or
\emph{she} from a name-containing prompt \citep{haider2026multigranular}.
We construct GP clean/counterfactual pairs from the reference templates and
names, matching name lengths under both tokenizers. All tasks use aligned clean/corrupted prompts with single-token answers. Each has 500 training and 100 validation examples; IOI has 500 test examples, and GP has 100. We retain only examples answered correctly by the full model. Dataset, sampling, and tokenization details are given in Appendix~\ref{app:hyper}.

\paragraph{Models and comparisons.}
We perform evaluations on frozen GPT-2 small \citep{radford2019language} and Llama-3.2-1B
\citep{grattafiori2024llama}. For each model--task pair, we compare standard
circuit discovery, which shares a single mask across tokens, with \arap under both node
and edge pruning. On IOI, we additionally evaluate human-defined routing using
the token-roles from \citet{haklay-etal-2025-position}, replacing the
learned router with fixed token-to-role assignments. The schemas define nine
roles for IOI-ABBA and eight for IOI-BABA, and \arap uses the same role counts.
\arap uses four learned roles for GP. We omit human-defined routing
for GP because no reference schema is available. Table~\ref{tab:task-roles} in Appendix~\ref{app:hyper} summarizes
these settings. Appendix~\ref{app:rolecount-ablation} ablates the number of roles.

\paragraph{Metrics.}

\emph{Circuit size.}
For node pruning, we report the percentage of component--token pairs
pruned, pooling attention neurons, MLP hidden units, and MLP outputs.
Closing a parent node also closes its children. For edge pruning, we report
the percentage of edge--token pairs pruned in the reduced circuit. Each
eligible component or edge is counted once per non-padding token. Exact
counts by family are provided in Appendix~\ref{app:component-counts}.

\emph{Faithfulness.}
We report the KL divergence
$\mathrm{KL}(p^{\mathrm{full}}\|p^{\mathrm{circuit}})$, computed over the
full vocabulary at the answer position.

\emph{Task performance.}
We report the mean correct-minus-distractor logit
margin $\overline{\Delta}$ and pairwise accuracy
$\Pr(\Delta\geq0)$, which counts ties as correct.

\paragraph{Training and evaluation.}
We optimize the pruning gates and router with AdamW
\citep{loshchilov2019decoupled}. Node pruning is trained for 1,000 epochs
with batch size 64, while edge pruning is trained for 500 epochs with batch
size 32.
We freeze the router after 70\% of training for node pruning and 50\% for
edge pruning.

We use deterministic masks and routing. Where possible, we select baseline
checkpoints to match the test KL of \arap. For edge pruning, all
methods operate on the same reduced circuit, defined by the attention heads
and MLPs retained by standard node pruning for the corresponding model--task
pair. Appendix~\ref{app:hyper} gives the learning rates, optimization
steps, sparsity warm-up, and remaining training settings.
Ablations of routing weight, load balancing, random seeds, and role count are reported in Appendices~\ref{app:routing-ablation}--\ref{app:rolecount-ablation}.
\section{Results}
\label{sec:results}

We compare \arap with Standard and Equal spacing across 12 settings:
two models, node and edge pruning, and three datasets, with human-defined
roles as an additional comparison on IOI. Equal spacing divides each
unpadded prompt into contiguous, evenly spaced bins and assigns a pruning
mask to each bin, using the same number of roles as \arap. Tables~\ref{tab:paper-node}
and~\ref{tab:paper-edge} report the results for seed 1337.
Appendices~\ref{app:ablations} and~\ref{app:component-counts} provide
ablations, random-seed repetitions, and exact component counts.

\begin{table*}[t]
\centering\small
\setlength{\tabcolsep}{3pt}
\begin{tabular}{@{}llrrr@{\hspace{14pt}}rrr@{}}
\toprule
 &  & \multicolumn{3}{c}{GPT-2 small} & \multicolumn{3}{c}{Llama-3.2-1B} \\
\cmidrule(lr){3-5}\cmidrule(lr){6-8}
Task & Assignment & Pruned (\%)$\uparrow$ & KL$\downarrow$ & Acc. (\%) & Pruned (\%)$\uparrow$ & KL$\downarrow$ & Acc. (\%) \\
\midrule
IOI-ABBA & Standard & 78.35 & 0.1385 & 100.0 & 87.10 & 0.1955 & 100.0 \\
 & Equal spacing & 79.27 & 0.1414 & 99.8 & 93.11 & 0.2243 & 99.0 \\
 & Human & 95.04 & 0.1139 & 100.0 & 96.54 & 0.1825 & 100.0 \\
 & \textbf{\arap} & 94.46 & 0.1102 & 100.0 & 95.62 & 0.1822 & 100.0 \\
\midrule
IOI-BABA & Standard & 78.43 & 0.1943 & 100.0 & 86.57 & 0.1991 & 100.0 \\
 & Equal spacing & 87.96 & 0.1695 & 100.0 & 93.80 & 0.2659 & 98.6 \\
 & Human & 93.99 & 0.1622 & 99.8 & 96.54 & 0.2128 & 100.0 \\
 & \textbf{\arap} & 92.78 & 0.1481 & 100.0 & 95.36 & 0.1790 & 100.0 \\
\midrule
GP & Standard & 86.09 & 0.1269 & 100.0 & 92.44 & 0.1718 & 100.0 \\
 & Equal spacing & 92.61 & 0.1407 & 100.0 & 95.60 & 0.1582 & 100.0 \\
 & \textbf{\arap} & 92.82 & 0.1591 & 100.0 & 95.79 & 0.1496 & 100.0 \\
\bottomrule
\end{tabular}
\caption{Node pruning on the test prompts (seed 1337). Pruned is the percentage of token--component pairs pruned, pooling attention neurons, MLP hidden units, and MLP outputs. Acc. is pairwise accuracy. Human denotes fixed IOI schema assignments.}
\label{tab:paper-node}
\end{table*}

\begin{table*}[t]
\centering\small
\setlength{\tabcolsep}{3pt}
\begin{tabular}{@{}llrrr@{\hspace{14pt}}rrr@{}}
\toprule
 &  & \multicolumn{3}{c}{GPT-2 small} & \multicolumn{3}{c}{Llama-3.2-1B} \\
\cmidrule(lr){3-5}\cmidrule(lr){6-8}
Task & Assignment & Pruned (\%)$\uparrow$ & KL$\downarrow$ & Acc. (\%) & Pruned (\%)$\uparrow$ & KL$\downarrow$ & Acc. (\%) \\
\midrule
IOI-ABBA & Standard & 86.78 & 0.1830 & 100.0 & 90.71 & 0.2310 & 100.0 \\
 & Equal spacing & 90.89 & 0.1685 & 100.0 & 91.67 & 0.2048 & 100.0 \\
 & Human & 93.54 & 0.1690 & 100.0 & 94.61 & 0.2086 & 100.0 \\
 & \textbf{\arap} & 91.23 & 0.1717 & 100.0 & 93.47 & 0.2005 & 100.0 \\
\midrule
IOI-BABA & Standard & 86.89 & 0.2153 & 100.0 & 91.14 & 0.2243 & 100.0 \\
 & Equal spacing & 89.68 & 0.2163 & 100.0 & 91.84 & 0.2707 & 100.0 \\
 & Human & 91.72 & 0.2190 & 100.0 & 94.97 & 0.1882 & 100.0 \\
 & \textbf{\arap} & 90.97 & 0.2141 & 100.0 & 92.35 & 0.2753 & 100.0 \\
\midrule
GP & Standard & 85.42 & 0.1021 & 100.0 & 93.83 & 0.2213 & 100.0 \\
 & Equal spacing & 87.69 & 0.0981 & 100.0 & 95.37 & 0.2235 & 100.0 \\
 & \textbf{\arap} & 88.57 & 0.1017 & 100.0 & 95.22 & 0.2140 & 100.0 \\
\bottomrule
\end{tabular}
\caption{Edge pruning on the test prompts (seed 1337). Pruned is the percentage of token--edge pairs pruned in the common eligible graph for each model and task. Acc. is pairwise accuracy.}
\label{tab:paper-edge}
\end{table*}

\arap prunes more pairs than the
shared-mask baseline in every setting. Averaged equally across the six
model--dataset combinations, the pruning rate increases by 9.64 percentage
points for nodes and 2.84 points for edges. \arap has lower KL than Standard in 10
of the 12 settings. It is higher for GPT-2 node pruning on GP and Llama
edge pruning on IOI-BABA. Pairwise accuracy is 100\% for all main-seed
\arap circuits.

Compared with Equal spacing, \arap prunes more in 11 of 12 settings,
gaining 4.08 percentage points for nodes and 0.78 points for edges on
average. \arap has lower KL than Equal spacing in 8 settings and also prunes more in 7 of these. The one pruning exception is
Llama edge pruning on GP, where Equal spacing prunes 95.37\% of pairs
and \arap prunes 95.22\%, with lower KL for \arap.
The original GP prompts vary little in length, so the name stays in the
same positional bin and the final token always falls in the last bin.
Cross-prompt agreement under Equal spacing is therefore 100\% for both
tokens, compared with 100\% for the name and 96.1\% for the final token
under \arap (Table~\ref{tab:cross-prompt}). When a longer opening shifts
the name by one token, it retains its original role in 100\% of edits
under \arap and 36.5\% under Equal spacing (Table~\ref{tab:opening-edits}).

\arap achieves similar token-weighted pruning rates to discovery with
human-defined roles on IOI. Human-defined routing prunes more in all 8 settings, by an average of 0.97 percentage points for nodes and 1.71 points for edges.
\arap has lower KL divergence than human-defined routing in all 4 IOI node settings and 2 of 4 IOI edge settings.
The learned assignments achieve these results without the role annotations
required by the human-defined comparison and also apply to GP, where no
reference schema is available.

\begin{figure*}[t]
    \centering
    \includegraphics[width=\textwidth]{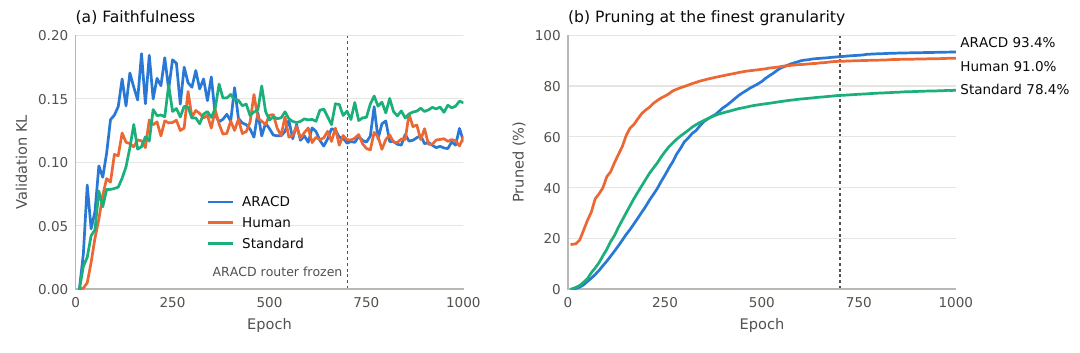}
    \caption{Training of GPT-2 node pruning on IOI-ABBA with standard,
    human-defined, and learned (\arap) assignments. (a) KL divergence on the
    validation prompts. (b) Percentage of stored mask entries pruned at the finest node
    granularity, pooling attention neurons, MLP hidden neurons, and MLP
    outputs. Both are measured every 10 epochs; the dashed line marks the
    epoch at which the \arap router is frozen.}
    \label{fig:training-trajectory}
\end{figure*}

Figure~\ref{fig:training-trajectory} shows the training trajectory on GPT-2
for IOI-ABBA. Early in training, \arap prunes a smaller fraction of stored mask entries and has higher validation KL than human-defined routing. By the final epoch, it prunes a larger fraction than both baselines, with validation KL close to that of human-defined routing. Table~\ref{tab:paper-node} weights
these masks by their use across test tokens.

\section{Analysis of Learned Roles}
\label{sec:analysis}

We analyze the roles learned by the router in three ways. First, we
measure how retained components are distributed across tokens to identify
where the discovered circuit is concentrated. Second, we edit names and
prompt prefixes to test whether role assignments remain stable. Third,
we examine which words share roles and compare the learned groups with
human-defined roles to understand the structure of these partitions.
All analyses use held-out test prompts and the final \arap circuits from
Tables~\ref{tab:paper-node}--\ref{tab:paper-edge}, without updating the
routers or masks.

\paragraph{Retention varies across tokens.}
Discovery with shared masks applies the same mask at every token. On IOI, names and
the final token occupy about 25\% of non-BOS tokens but account for 76--86\%
of retained component--token pairs in all 4 node circuits. We obtain
these shares by counting each retained component at every token assigned
to its role. For role-specific edges, the share at these locations is lower
(38--70\%). The final token retains more role-specific edges
than other tokens on average in all 4 circuits. These distributions
show the variation that a shared mask cannot express; they measure
retained structure rather than individual tokens' causal importance.
Table~\ref{tab:kept-by-token} in Appendix~\ref{app:role-validation}
provides the per-circuit breakdown and accompanying counting rules.

\begin{figure}[t]
\centering
\includegraphics[width=\columnwidth]{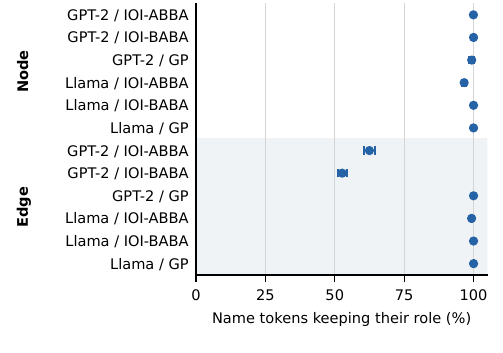}
\caption{Percentage of name tokens retaining their role after name
substitution. Error bars are 95\% bootstrap
intervals over test prompts.}
\label{fig:role-retention}
\end{figure}

\paragraph{Roles persist under prompt edits.}
We replace names consistently with other single-token names while preserving
token positions. At least 96\% of name tokens keep their roles after substitution
in 10 of 12 circuits (Figure~\ref{fig:role-retention}). The two exceptions
are GPT-2 edge pruning on IOI-ABBA (62.5\%) and IOI-BABA (52.7\%), where
assignments are sensitive to the choice of name.

We also replace opening phrases with unseen phrases of different lengths,
keeping the router and masks frozen. Across the three datasets, 97.1--100\%
of name tokens retain their original \arap role, compared with 36.5--60.3\%
under Equal spacing. \arap achieves 100\% pairwise accuracy on the edited prompts in all three datasets. Its pooled KL rises on IOI-ABBA and GP and falls on IOI-BABA. On the original IOI prompts,
the same name mention also receives the same role across prompt pairs more
often on average under \arap than under Equal spacing.
Appendix~\ref{app:role-validation} gives the results for both comparisons.

\paragraph{Recurring verbs share roles.}
We identify lexical verbs in the same held-out prompts using a manually
labelled vocabulary, without changing the prompts or training the router.
For each circuit, we count how many verb occurrences are assigned to each
role and report the percentage assigned to the most common role.
This role contains a majority of
verbs in 11 of 12 circuits, covering 66.2\% on average across circuits.
We also compare assignments for the two forms \emph{gave} and \emph{give}:
all their occurrences share
one role within each of the 8 IOI circuits, over 402--430 occurrences
per circuit. The router thus groups these two verb forms consistently
across prompts.
Appendix~\ref{app:linguistic-roles} gives the annotation and token-alignment rules,
counting procedure, and per-circuit results.

\begin{figure}[t]
\centering
\includegraphics[width=\columnwidth]{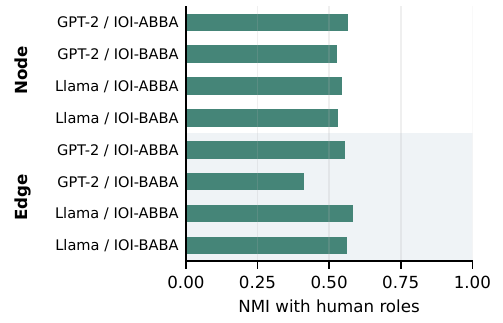}
\caption{Agreement between learned and human-defined IOI roles, measured
by NMI over test tokens. GP is excluded because it has no reference schema.}
\label{fig:role-agreement}
\end{figure}

\paragraph{Learned roles split and merge human groups.}
We compare learned and human-defined IOI partitions using normalized
mutual information (NMI), which is independent of role numbering:
0 indicates independent partitions and 1 identical groupings. NMI ranges
from 0.41 to 0.58 across the 8 IOI circuits, with 7 above 0.5.
Figure~\ref{fig:role-agreement} gives the per-circuit agreement.

The differences involve both finer and coarser groupings. For example,
the human schema treats ``to the hospital,'' as one span; GPT-2 node
pruning on IOI-ABBA assigns \emph{to}, \emph{the}, \emph{hospital}, and
the comma to four roles. This first-clause remainder is split in every
test prompt, averaging 3.6--4.7 learned roles across circuits. Conversely,
\textbf{the first subject and indirect-object names share a learned role in over
99\% of prompts in 5 of 8 circuits, despite having separate human-defined 
roles.} Together with the circuit discovery results, these splits and merges show
that effective role-specific masks need not reproduce human schema
boundaries. Appendix~\ref{app:role-validation} defines the comparison measures.

\section{Conclusion}

We introduced \arap, which extends mask-based node and edge pruning with
role-specific masks and a router that learns the roles during circuit discovery.
Discovery with shared masks retains or removes a component for the whole prompt, and
schema-based approaches fix the roles before discovery. \arap instead learns which tokens share components for the circuit discovery objective.

Across two models, node and edge pruning, and three tasks, \arap prunes more
component--token or edge--token pairs than standard pruning in all 12 settings,
with lower KL divergence in 10. It also prunes more than Equal spacing in
11 settings. On indirect object identification, its pruning rates approach
those obtained with human-defined roles without using role annotations. The learned roles remain
stable under changes to the prompt in most circuits and agree partially
with the human-defined roles. In all 4 IOI node circuits, most retained component--token pairs lie at the name tokens and the final token, as they do with human-defined roles. We plan to test \arap on natural and challenging datasets, where roles may be even harder to define by hand. The need for aligned clean–corrupted prompt pairs currently limits which datasets we can use.

\section*{Limitations}

Our evaluation is limited to circuit discovery on template-generated tasks for which counterfactual corruptions are available; free-form text and multi-token generation remain untested. Discovery depends on aligned clean–corrupted prompt pairs and ablation choices \citep{miller2024transformer}. Although \arap learns token-to-role assignments, the number of roles is prescribed by the human-designed schema for IOI and fixed at four for GP; Appendix~\ref{app:rolecount-ablation} reports ablations over the role count. All edge-level comparisons start from the same node-pruned circuit, ensuring a common baseline but precluding recovery of components discarded during node pruning. Finally, reported pruning percentages quantify reductions in component counts and role-specific mask entries rather than computational savings. Masks introduce additional parameters, routing requires features from the frozen model, and we do not benchmark inference speedups or memory savings.

\section*{Use of AI Writing Assistance}
We used a language-model assistant to improve the clarity and presentation of the manuscript. The authors are responsible for the experimental design, results, and scientific claims.

\bibliography{custom}

\appendix
\section{Masks and Circuit Size}
\label{app:hardconcrete}

\paragraph{Hard Concrete masks.}
Following the parameterization of \citet{haider2026multigranular}, each
component mask has a positive parameter $\alpha_c$, optimized through
$\log\alpha_c$. The Hard Concrete relaxation
\citep{louizos2018learning} is sampled as
\begin{equation}
\begin{gathered}
m_c=\mathcal H(\alpha_c,\tau_{\mathrm{HC}}),\\
\mathcal H(\alpha_c,\tau_{\mathrm{HC}})
=\min\bigl(1,\max(0,s_c(\zeta-\gamma)+\gamma)\bigr),\\
s_c=\sigma\!\left(
\frac{\log u_c-\log(1-u_c)+\log\alpha_c}{\tau_{\mathrm{HC}}}
\right),\\
u_c\sim\mathcal U(0,1).
\end{gathered}
\label{eq:hardconcrete}
\end{equation}
Here $\sigma$ is the sigmoid, $\tau_{\mathrm{HC}}$ is the gate temperature,
and $\gamma<0$, $\zeta>1$ stretch the distribution before clipping it to
$[0,1]$. We use $\tau_{\mathrm{HC}}=2/3$, $\gamma=-0.1$, and $\zeta=1.1$,
with $\log\alpha_c\sim\mathcal U(2.5,3.5)$ at initialization. With roles,
each role-specific gate has its own parameter $\alpha_{c,r}$ and sample
$u_{c,r}$; the same equations apply with indices $(c,r)$.

The expected $L_0$ contribution of the relaxed mask is its probability
of being nonzero:
\begin{equation}
\begin{aligned}
L_0(m_c)&=P(m_c>0)\\
&=\sigma\!\left(\log\alpha_c-
\tau_{\mathrm{HC}}\log\frac{-\gamma}{\zeta}\right).
\end{aligned}
\label{eq:l0}
\end{equation}
This is the differentiable quantity averaged in the sparsity penalty.
It is not the probability of passing a binary threshold at $1/2$.

\paragraph{Binary forward pass and extraction.}
Our node and edge implementations use a binary forward mask and the
straight-through gradient of the relaxation:
\begin{equation}
m_c^{\mathrm{train}}
=\mathrm{sg}\!\left(\mathbf 1[m_c>1/2]-m_c\right)+m_c.
\end{equation}
Thus, Eqs.~\eqref{eq:unified-mask} and~\eqref{eq:role-mask} pass either the
clean or corrupted activation in the forward pass. The sparsity penalty
still uses Eq.~\eqref{eq:l0}. At evaluation, the gate uses the noise-free
value $\min(1,\max(0,\sigma(\log\alpha_c)(\zeta-\gamma)+\gamma))$
and thresholds it at $1/2$. With our symmetric stretch constants this is
\begin{equation}
m_c^{\mathrm{eval}}=\mathbf 1[\log\alpha_c>0].
\label{eq:mask-eval}
\end{equation}
The extraction threshold therefore applies to the deterministic gate,
not to its nonzero probability in Eq.~\eqref{eq:l0}. These binary masks,
including closure inherited from parent masks, determine the reported
circuit sizes.

\paragraph{Node groups and weights.}
For node pruning, the sparsity penalty averages nonzero gate probabilities within
component groups, then applies group weights and training schedules
\citep{haider2026multigranular}:
\begin{equation}
\begin{split}
\mathrm{sparsity}(\mathbf{m}) &= \frac{\omega}{|\mathcal{G}|}\sum_{g\in\mathcal{G}}
  w_g\,\delta(g)\,\mathrm{sparsity}_g,\\
\mathrm{sparsity}_g &= \frac{1}{|g|}\sum_{c\in g}P(m_c>0),
\end{split}
\label{eq:size-groups}
\end{equation}
where $\mathcal{G}$ partitions the components into groups $g$ of one kind at
one layer, $\mathrm{sparsity}_g$ is the mean over its relaxed gates of the nonzero
probability in Eq.~\eqref{eq:l0},
$w_g$ is a fixed weight for the kind of group $g$, and
\begin{equation}
\begin{gathered}
\delta(g) = 1 + c_{\text{depth}}\,\frac{L-1-\ell(g)}{L-1},\\
\omega = \min\bigl(1,\ \text{step}/S_{\text{warm}}\bigr)
\end{gathered}
\label{eq:schedules}
\end{equation}
are a mild depth factor, which charges early layers slightly more than late
ones, and a linear warm-up over the first $S_{\text{warm}}$ optimization steps;
$\ell(g)\in\{0,\dots,L-1\}$ is the layer of group $g$ in an $L$-layer model.
Both are fixed, not trained. With roles, $\mathrm{sparsity}(\mathbf{m}_r)$ applies
Eq.~\eqref{eq:size-groups} to the masks of role $r$. For node pruning, each
layer contributes six groups: the attention block, the attention heads, the
attention neurons, the MLP block, the MLP hidden neurons and the MLP output
neurons. The training density uses each group's own gate probabilities;
parent closure is applied in the circuit and in reported counts. Group
weights are given in Table~\ref{tab:hyper}.

\paragraph{Edge pruning.}
Edge pruning runs on the components kept by standard node pruning: for each
model and dataset, all assignment conditions start from the same node circuit.
Table~\ref{tab:nodestart} gives the size of each starting circuit. Senders are the embeddings and the kept heads and MLPs;
receivers are the query, key and value inputs of the kept heads, the inputs of
the kept MLPs and the final residual stream. Each receiver has one mask per
sender upstream of it. Query, MLP and output masks have one row per role, but key
and value masks have a single row shared by all roles, because their outputs
can be used by multiple later tokens.
Fixed assignments use Eq.~\eqref{eq:objective-base}, while learned
assignments use Eq.~\eqref{eq:objective-auto}. These objectives replace
the KL divergence loss, Lagrangian sparsity target and additional node masks of
\citet{bhaskar2024finding}.

\paragraph{Edge sparsity and routing penalties.}
The edge density uses the warm-up factor $\omega$ from
Eq.~\eqref{eq:schedules}, with the pruning trade-off applied outside the
density as in Eq.~\eqref{eq:objective-base}:
\begin{equation}
\begin{gathered}
\mathrm{sparsity}(\mathbf{m}_r)
  = \frac{\omega}{|\mathcal{G}|}
    \sum_{g\in\mathcal{G}}\overline{\ell_0}(g,r),\\
\overline{\ell_0}(g,r)
  = \frac{1}{|g|}\sum_{c\in g}P(m_{c,r}>0),
\end{gathered}
\label{eq:sparsity-edge}
\end{equation}
where each instantiated receiver gate object is one group in $\mathcal{G}$.
There are no group-specific weights or depth factors. Shared key and value
groups contribute the same cost to every role. Node densities instead use
the fixed group weights in Eq.~\eqref{eq:size-groups}.

\paragraph{Loss weights.}
Table~\ref{tab:hyper} in Appendix~\ref{app:hyper} gives the pruning and
routing weights and the balance-schedule endpoints used in
Eq.~\eqref{eq:objective-auto}. Appendix~\ref{app:router} defines how the
balance weight changes during training.

\paragraph{Reported pruning.}
For Tables~\ref{tab:paper-node} and~\ref{tab:paper-edge}, let $T$ be the
set of non-padding test-token occurrences and $C$ the set of eligible nodes or
edges of the family being counted. With deterministic routing, the percentage
pruned is $100\sum_{t\in T}\sum_{c\in C}\mathbf{1}[c\text{ is closed at }t]/(|T|\,|C|)$.
For nodes, a closed parent closes its descendants. The overall rate pools
only attention neurons, MLP hidden units, and MLP outputs, so parent gates
are not counted a second time. For edges, query, key, value, MLP, and output
edges all enter the total. A shared key or value edge contributes once per
token. Under Standard, the same mask applies to every token. For the
stored-mask ablations in Appendix~\ref{app:ablations}, each role-specific
mask entry is counted once, including entries for unused roles.

\section{Router Details}
\label{app:router}

\paragraph{Input.}
$\mathbf h^{\mathrm{full}}_2(t)$ is the residual stream after the second transformer block of the frozen
model (hidden state $2$, counting the embedding output as $0$), computed on the
clean prompt; the corrupted prompt never reaches the router. The normalized
prompt token index $\frac{t-1}{T-1}$ is $0$ for the first token and $1$ for the last, so
prompts of different lengths are comparable; $T$ is the unpadded prompt
length, and we set $\pi_t=0$ when $T=1$. The concatenation
$[\mathbf h^{\mathrm{full}}_2(t);\frac{t-1}{T-1}]$ is layer-normalized with a learned gain and bias. Both
models use no router feature dropout. The scores are a linear readout
of the normalized features, as in Eq.~\eqref{eq:router}:
$\mathbf s_t=W\,\mathrm{LN}([\mathbf h^{\mathrm{full}}_2(t);\pi_t])+\mathbf b$ with $\pi_t=(t-1)/(T-1)$.
The readout weights are initialized from $\mathcal N(0,0.01^2)$ and its
bias from zero.

\paragraph{Training.}
Let $y_t$ be the one-hot vector of the role $r_t$ and $N$ the number of
non-padding tokens in a batch. In the following batch averages, $t$
ranges over those tokens, so that $f_r=\frac1N\sum_t y_{t,r}$. The mask of
component $c$ at prompt token index $t$ is $m_{c,r_t}=\sum_r y_{t,r}\,m_{c,r}$, which
enters Eq.~\eqref{eq:role-mask}. With the
straight-through estimator, $y_t$ is used as is in the forward pass and treated
as $\mathrm{softmax}\bigl((\mathbf s_t+\boldsymbol\epsilon_t)/\tau\bigr)$ in
the backward pass, which is how $\mathcal{L}_{\text{faith}}$ and
$\mathcal{L}_{\text{task}}$ reach the router; $f_r$ in
$\mathcal{L}_{\text{router}}$ of Eq.~\eqref{eq:route} is differentiated the same
way. Both $\mathcal{L}_{\text{prune}}$ and $\mathcal{L}_{\text{router}}$
include their respective coefficients, as defined in Eq.~\eqref{eq:route}.
In $\mathcal{L}_{\text{prune}}$, $f_r$ is detached so only mask parameters
receive gradients; in $\mathcal{L}_{\text{router}}$, the per-role sparsity
cost is detached so only router parameters receive gradients.
In $\mathcal{L}_{\text{bal}}$ of Eq.~\eqref{eq:router-reg}, $f_r$ is held
constant and the gradient flows through $\bar p_r=\frac1N\sum_t[\mathrm{softmax}(\mathbf s_t)]_r$, as in
\citet{fedus2022switch}.

\paragraph{Temperature, balance, and freezing schedules.}
For epoch $j\in\{1,\ldots,E\}$, define training progress as
$\rho=(j-1)/(E-1)$, measured over all training epochs, including those
with a frozen router. Both schedules are updated once per epoch:
\begin{equation}
\begin{aligned}
\tau(\rho)&=\tau_{\mathrm{start}}
\left(\frac{\tau_{\mathrm{end}}}{\tau_{\mathrm{start}}}\right)^\rho,\\
\beta(\rho)&=(1-\rho)\beta_{\mathrm{start}}
+\rho\beta_{\mathrm{end}}.
\end{aligned}
\label{eq:router-schedules}
\end{equation}
The temperature decreases geometrically from $2$ at the first epoch to
$0.25$ at the final epoch. It controls the softness of the straight-through
surrogate: for fixed scores and Gumbel noise, dividing by $\tau>0$ leaves
the forward argmax unchanged. The balance weight decreases linearly from
$\beta_{\mathrm{start}}$ at the first epoch to $\beta_{\mathrm{end}}$
at the final epoch, gradually reducing the pressure for balanced role
usage while the router is learning. Table~\ref{tab:hyper} in
Appendix~\ref{app:hyper} gives the model-specific endpoints.

At $\rho\geq\rho_{\mathrm{freeze}}$, with
$\rho_{\mathrm{freeze}}=0.7$ for nodes and $0.5$ for edges, we disable
Gumbel noise and stop updating the router's readout and layer-normalization
parameters. Routing then uses $r_t=\argmax_r s_{t,r}$ while the masks
continue training. Thus the router stops learning before either schedule
reaches its final endpoint: subsequent temperature and balance-weight
values no longer affect router updates. Table~\ref{tab:hyper} summarizes
the schedules and optimization settings.

\section{Experimental Details}
\label{app:hyper}

\paragraph{Data construction and filtering.}
IOI uses the clean/counterfactual CSVs and span schemas released by
\citet{haklay-etal-2025-position}. GP recombines the reference dataset's
templates and names \citep{haider2026multigranular}, replacing a name
with one associated with the opposite pronoun. Counterfactual names are
matched in token length under both model tokenizers. The construction
adds pairs to the reference examples before correctness filtering.

GPT-2 eligibility uses the recorded top-answer correctness filter;
Llama re-tokenizes and recomputes dense-model top-1 correctness.

\paragraph{Sampling and tokenization.}
We sample 500 training examples uniformly without replacement from the
circuit-labelled pool using the run seed. We shuffle the separate
evaluation pool with seed$+1$, take the first 100 examples for validation,
and take the next 500 for IOI testing or 100 for GP testing. The source
split labels keep training and evaluation examples separate; validation
and test examples are also disjoint. Within a model, task, and seed, all
conditions use the same sampling procedure; eligible prompts can differ
between models. Table~\ref{tab:task-roles} gives the evaluated split sizes.

We prepend BOS, right-pad prompts, and reject examples that exceed the
length limit, have unequal clean/counterfactual token lengths, or have
answers spanning more than one token. Llama's human span boundaries are
translated from GPT-2 token offsets through character offsets. BOS
belongs to the first span; padding is excluded from attention, routing
shares, and losses. All tasks have one next-token answer prediction and
use the same correct-minus-distractor logit margin, equivalently the
log-probability difference. The KL divergence and hinge losses are averaged over
examples in a batch.

\paragraph{Models and edge initialization.}
Table~\ref{tab:models} gives the model architectures. GPT-2 weights use
float32, and CUDA Llama weights use bfloat16; gates and router computations
use float32. Model dropout is disabled. Llama uses four query heads per
key--value head. Every edge condition uses the coarse active-head and
active-MLP set from the same task-specific standard node checkpoint
at epoch 1,000, the starting circuits of Table~\ref{tab:nodestart}. The pretrained weights remain
frozen; edge gates and the learned router are newly initialized, and the
node checkpoint's fine-grained masks are not reapplied.

\paragraph{Optimization and schedules.}
Table~\ref{tab:hyper} lists the settings for the objective
in Eq.~\eqref{eq:objective-auto}. AdamW uses betas $(0.9,0.999)$,
epsilon $10^{-8}$ and weight decay $0.01$, with separate gate and router
parameter groups in \arap. The constant learning rates are $0.06$ for
gates and $0.0018$ for the router. Gradient clipping and router settling
are disabled. The final incomplete batch is retained,
giving $\lceil500/64\rceil=8$ batches per node epoch and
$\lceil500/32\rceil=16$ per edge epoch. Both stages have 8,000 updates and
a 2,000-update linear sparsity warm-up. Epoch progress is
$(j-1)/(E-1)$, so freeze fractions $0.7$ and $0.5$ first apply at epochs
701/1,000 and 251/500. Gates continue stochastic training after the router
freezes. Evaluation uses deterministic gates and noise-free routing. The additional experiments in
Appendix~\ref{app:ablations} retain their own controls.

\paragraph{Compute.}
Tracked launches use one GPU per experiment on A100 instances with
20 or 40\,GB of allocated memory. The model weights are never updated.

\begin{table}[!htbp]
\centering\small
\setlength{\tabcolsep}{3pt}
\begin{tabular}{@{}lrrrrr@{}}
\toprule
Task & Train & Val. & Test & $R_{\mathrm{human}}$ & $R_{\mathrm{ARACD}}$\\
\midrule
IOI-ABBA & 500 & 100 & 500 & 9 & 9\\
IOI-BABA & 500 & 100 & 500 & 8 & 8\\
GP & 500 & 100 & 100 & -- & 4\\
\bottomrule
\end{tabular}
\caption{Split sizes and configured role counts. Standard pruning uses
$R=1$ throughout. Equal spacing uses the same $R$ as \arap. GP has no human-defined comparison.}
\label{tab:task-roles}
\end{table}

\begin{table}[!htbp]
\centering\small
\setlength{\tabcolsep}{3pt}
\begin{tabular}{@{}lrrrrr@{}}
\toprule
Model & Layers & Q & KV & $d_{\mathrm{model}}$ & $d_{\mathrm{ff}}$\\
\midrule
GPT-2 & 12 & 12 & 12 & 768 & 3{,}072\\
Llama & 16 & 32 & 8 & 2{,}048 & 8{,}192\\
\bottomrule
\end{tabular}
\caption{Frozen model architectures. Q and KV are query and key--value
head counts per layer.}
\label{tab:models}
\end{table}

\begin{table}[!htbp]
\centering\small
\setlength{\tabcolsep}{3pt}
\begin{tabular}{@{}llrrrr@{}}
\toprule
Model & Task & Heads & MLPs & Senders & Edges\\
\midrule
GPT-2 & IOI-ABBA & 47 & 12 & 60 & 4{,}394\\
 & IOI-BABA & 47 & 12 & 60 & 4{,}431\\
 & GP & 43 & 11 & 55 & 3{,}525\\
\addlinespace
Llama & IOI-ABBA & 100 & 16 & 117 & 17{,}597\\
 & IOI-BABA & 101 & 16 & 118 & 17{,}918\\
 & GP & 57 & 10 & 68 & 5{,}563\\
\bottomrule
\end{tabular}
\caption{The common starting circuit for each edge comparison. Senders
include embeddings, active query heads and active MLP blocks; Edges
counts candidate gates with $R=1$, including grouped-query K/V receivers.}
\label{tab:nodestart}
\end{table}

\begin{table*}[!tp]
\centering\small
\setlength{\tabcolsep}{4pt}
\begin{tabular}{@{}llcc@{}}
\toprule
 & & GPT-2 & Llama\\
\midrule
\multicolumn{4}{l}{\emph{Masks and size}}\\
$\tau_{\mathrm{HC}},\gamma,\zeta$ & Hard Concrete constants & \multicolumn{2}{c}{$2/3,-0.1,1.1$}\\
$\log\alpha_c$ & initialization & \multicolumn{2}{c}{$\mathcal U(2.5,3.5)$}\\
 & training forward pass & \multicolumn{2}{c}{binary, straight-through gradient}\\
 & evaluation & \multicolumn{2}{c}{kept if $\log\alpha_c>0$}\\
$w_g$ & attention block / head / neuron weights & \multicolumn{2}{c}{$0.5/0.8/0.15$}\\
 & MLP block / hidden / output weights & \multicolumn{2}{c}{$0.5/1/1$}\\
$c_{\mathrm{depth}}$ & fixed node depth factor & \multicolumn{2}{c}{$0.1$}\\
$S_{\mathrm{warm}}$ & sparsity warm-up & \multicolumn{2}{c}{2,000 updates (25\%)}\\
\midrule
\multicolumn{4}{l}{\emph{Objective}}\\
$\lambda_{\text{prune}}$ & pruning weight & $0.762$ & $0.865$\\
$\kappa$ & target margin & \multicolumn{2}{c}{$4$}\\
$\lambda_{\text{router}}$ & node routing weight & $0.095$ & $0.054$\\
$\beta_{\mathrm{start}}\to\beta_{\mathrm{end}}$ & balance schedule, linear & $0.057\to0.019$ & $0.032\to0.011$\\
\midrule
\multicolumn{4}{l}{\emph{Router, learned assignments only}}\\
 & features & \multicolumn{2}{c}{clean residual after block 2 and normalized index}\\
 & feature dropout & \multicolumn{2}{c}{none}\\
$\tau$ & Gumbel-softmax temperature & \multicolumn{2}{c}{$2\to0.25$, geometric}\\
$\rho_{\mathrm{freeze}}$ & node router freeze point & \multicolumn{2}{c}{$0.7$ (epoch 701)}\\
\midrule
\multicolumn{4}{l}{\emph{Optimization}}\\
 & optimizer & \multicolumn{2}{c}{AdamW}\\
 & gate / router learning rates & \multicolumn{2}{c}{$0.06/0.0018$}\\
 & router/gate learning-rate ratio & \multicolumn{2}{c}{$0.03$}\\
 & node batch size / epochs & \multicolumn{2}{c}{$64/1{,}000$ (8,000 updates)}\\
 & node maximum padded length & \multicolumn{2}{c}{64 tokens}\\
 & main-result seed & \multicolumn{2}{c}{1337}\\
\midrule
\multicolumn{4}{l}{\emph{Edge pruning, where it differs}}\\
$\lambda_{\text{router}}$ & edge routing weight & $0.038$ & $0.043$\\
 & depth factor & \multicolumn{2}{c}{none}\\
$\rho_{\mathrm{freeze}}$ & edge router freeze point & \multicolumn{2}{c}{$0.5$ (epoch 251)}\\
 & edge batch size / epochs & \multicolumn{2}{c}{$32/500$ (8,000 updates)}\\
 & edge maximum padded length & \multicolumn{2}{c}{32 tokens}\\
\midrule
 & node gate parameters ($R=9$) & $499{,}176$ & $1{,}774{,}368$\\
 & router parameters ($R=9$) & $8{,}468$ & $22{,}548$\\
\bottomrule
\end{tabular}
\caption{Training settings. Router-specific entries apply only to
\arap; Standard, Equal spacing, and human-defined assignments train gates alone.
Loss weights correspond to Eq.~\eqref{eq:objective-auto} and are rounded
to three decimal places.
Fixed constants and initialization values are distinguished from
learned parameters. Edge pruning shares the remaining node settings.}
\label{tab:hyper}
\par\medskip
\centering\small
\setlength{\tabcolsep}{4pt}
\begin{tabular}{@{}lrrrrrrrrr@{}}
\toprule
$\lambda_{\text{router}}$ & Attn. blocks & Heads & Neurons & MLP blocks & Hidden & Output & \shortstack{KL\\divergence$\downarrow$} & Acc. (\%) & Roles used \\
\midrule
0.057 & 81.48 & 93.21 & 94.54 & 87.04 & 96.13 & 92.99 & 0.1094 & 100.0 & 9/9 \\
0.095 (main) & 83.33 & 92.98 & 94.63 & 78.70 & 94.10 & 89.29 & 0.1102 & 100.0 & 9/9 \\
0.133 & 80.56 & 92.05 & 93.88 & 75.93 & 92.73 & 87.61 & 0.1208 & 100.0 & 9/9 \\
0.762 ($=\lambda_{\text{prune}}$) & 52.78 & 76.93 & 81.62 & 43.52 & 74.71 & 64.53 & 0.1152 & 100.0 & 5/9 \\
\bottomrule
\end{tabular}
\caption{Routing-weight ablation for GPT-2 node pruning on IOI-ABBA.
Component columns are percentages pruned over all stored role masks,
including those of unused roles. The main-table run has
$\lambda_{\text{router}}=0.095$; the last row has $\lambda_{\text{router}}=\lambda_{\text{prune}}=0.762$.}
\label{tab:abl-route}
\end{table*}

\section{Additional Experiments}
\label{app:ablations}

Each experiment changes one setting of the main-table run for one model,
pruning level, and dataset, and keeps every other setting, including the
data and the random seed unless stated. The routing-weight, load-balancing, and role-count ablations report the fraction
of stored mask entries pruned. The seed and router-input experiments use the
token-weighted measure of Tables~\ref{tab:paper-node} and~\ref{tab:paper-edge}.
Coefficients refer to the objective in Eq.~\eqref{eq:objective-auto}.

\subsection{Routing Weight}
\label{app:routing-ablation}

We vary the routing weight $\lambda_{\text{router}}$ for GPT-2 node pruning on IOI-ABBA.
Table~\ref{tab:abl-route} reports pruning, KL divergence, and the number of roles in
use for each value. Lowering the weight slightly reduces KL divergence (from 0.1102
to 0.1094) and prunes more MLP components. Raising it increases KL divergence to
0.1208 and reduces pruning in every family. The last row sets $\lambda_{\text{router}}$
equal to the pruning weight $\lambda_{\text{prune}}$, so that the routing and sparsity
terms act with the same strength, as they would without the separation of
\S\ref{subsec:arap}. The router then abandons 4 of the 9 roles, KL divergence
rises to 0.1152, and the pruning percentages fall sharply, because the
masks of the unused roles receive no sparsity pressure and stay largely
open. Stronger sparsity pressure on the router therefore leaves more stored mask entries open. All 4 runs retain 100\% pairwise accuracy.

\subsection{Load Balancing}
\label{app:balance-ablation}

We remove $\mathcal{L}_{\text{bal}}$ by setting its weight $\beta$ to zero
for the whole run, in 3 settings. Table~\ref{tab:abl-balance} compares
each of these runs with its main-table run. Without
it the router no longer uses all of its roles: 3 of 9, 4 of
9, and 6 of 8 roles receive tokens, and a single role takes
72--76\% of them, against 13--19\% for the largest role of the
corresponding main-table runs. Removing the balance loss lowers KL in both node settings and raises it from 0.2141 to 0.2301 in the edge setting. The percentage pruned falls sharply, because it counts every
stored role mask and the masks of unused roles receive no sparsity pressure
and stay largely open. Weighting each role's mask by its share of tokens
instead, removing the balance loss changes the weighted pruning rate by at most 1.2 percentage points in these 3 settings. The balance loss thus
acts as a lever on the number of roles kept in use.

\subsection{Random Seeds}
\label{app:seed-repetitions}

We repeat each of the 12 \arap settings with two additional seeds.
The seed changes the sampled training, validation, and test prompts,
initialization, batch order, and training noise. Edge runs use the same
starting graph for each model and task. Table~\ref{tab:abl-seeds} gives
all three runs. The within-setting range of pruning rates is less than
1 percentage point in 11 settings and 2.39 points for Llama edge pruning
on IOI-BABA. KL varies more in some settings, particularly Llama edge
pruning on IOI-ABBA (0.1795--0.2954). Pairwise accuracy ranges from
99.8\% to 100\%.

\begin{table*}[!tp]
\begin{minipage}{0.72\textwidth}
\centering\small
\setlength{\tabcolsep}{2.5pt}
\begin{tabular}{@{}llrrrr@{}}
\toprule
Setting & $\mathcal{L}_{\text{bal}}$ & Pruned & \shortstack{KL\\divergence$\downarrow$} & Roles & Largest\\
\midrule
GPT-2 node & main & 93.38 & 0.1102 & 9/9 & 14.3 \\
IOI-ABBA & removed & 57.52 & 0.1062 & 3/9 & 72.4 \\
\addlinespace[2pt]
Llama node & main & 94.76 & 0.1822 & 9/9 & 12.9 \\
IOI-ABBA & removed & 51.11 & 0.1754 & 4/9 & 76.2 \\
\addlinespace[2pt]
GPT-2 edge & main & 94.54 & 0.2141 & 8/8 & 18.7 \\
IOI-BABA & removed & 85.14 & 0.2301 & 6/8 & 72.4 \\
\bottomrule
\end{tabular}
\caption{Removing the load-balancing loss. Pruned is the percentage of
stored mask entries pruned, counting the finest node components for node pruning and all edge families for edge pruning. Roles is the number of roles
that receive test tokens, and Largest is the percentage of test tokens
assigned to the most used role.}
\label{tab:abl-balance}
\end{minipage}
\par\medskip
\centering\small
\setlength{\tabcolsep}{3.5pt}
\begin{tabular}{@{}llrrrr@{\hspace{9pt}}rrrr@{}}
\toprule
 &  & \multicolumn{4}{c}{GPT-2 small} & \multicolumn{4}{c}{Llama-3.2-1B} \\
\cmidrule(lr){3-6}\cmidrule(lr){7-10}
Pruning & Task & Seed & Pruned (\%) & KL$\downarrow$ & Acc. (\%) & Seed & Pruned (\%) & KL$\downarrow$ & Acc. (\%) \\
\midrule
Node & IOI-ABBA & 1337 & 94.46 & 0.1102 & 100.0 & 1337 & 95.62 & 0.1822 & 100.0 \\
 &  & 5774 & 93.79 & 0.1227 & 100.0 & 7687 & 96.27 & 0.2245 & 99.8 \\
 &  & 77903 & 93.52 & 0.1069 & 100.0 & 99532 & 96.43 & 0.1754 & 100.0 \\
\addlinespace[2pt]
 & IOI-BABA & 1337 & 92.78 & 0.1481 & 100.0 & 1337 & 95.36 & 0.1790 & 100.0 \\
 &  & 7694 & 92.79 & 0.1584 & 100.0 & 6654 & 95.72 & 0.1716 & 100.0 \\
 &  & 46161 & 93.41 & 0.1492 & 100.0 & 13850 & 95.30 & 0.1728 & 100.0 \\
\addlinespace[2pt]
 & GP & 1337 & 92.82 & 0.1591 & 100.0 & 1337 & 95.79 & 0.1496 & 100.0 \\
 &  & 2328 & 93.42 & 0.1750 & 100.0 & 2706 & 95.62 & 0.1402 & 100.0 \\
 &  & 37863 & 93.55 & 0.1949 & 100.0 & 99714 & 96.27 & 0.1343 & 100.0 \\
\midrule
Edge & IOI-ABBA & 1337 & 91.23 & 0.1717 & 100.0 & 1337 & 93.47 & 0.2005 & 100.0 \\
 &  & 8290 & 92.11 & 0.1662 & 100.0 & 4686 & 93.88 & 0.1795 & 100.0 \\
 &  & 57621 & 91.68 & 0.1702 & 100.0 & 52055 & 94.36 & 0.2954 & 100.0 \\
\addlinespace[2pt]
 & IOI-BABA & 1337 & 90.97 & 0.2141 & 100.0 & 1337 & 92.35 & 0.2753 & 100.0 \\
 &  & 1520 & 91.81 & 0.2216 & 100.0 & 5827 & 94.74 & 0.2220 & 100.0 \\
 &  & 57993 & 91.25 & 0.2040 & 100.0 & 61464 & 92.97 & 0.2741 & 99.8 \\
\addlinespace[2pt]
 & GP & 1337 & 88.57 & 0.1017 & 100.0 & 1337 & 95.22 & 0.2140 & 100.0 \\
 &  & 8779 & 88.10 & 0.0931 & 100.0 & 6321 & 95.57 & 0.2098 & 100.0 \\
 &  & 78488 & 88.25 & 0.0975 & 100.0 & 94693 & 95.50 & 0.1903 & 100.0 \\
\bottomrule
\end{tabular}
\caption{Three \arap runs per setting. Seed 1337 is the main-table run. Each other seed has its own sampled prompts and training randomness. Pruned is token-weighted and Acc. is pairwise accuracy. All values use the final checkpoint.}
\label{tab:abl-seeds}
\par\bigskip
\centering
\begin{minipage}[t]{0.48\textwidth}
\vspace{0pt}
\centering\small
\setlength{\tabcolsep}{4pt}
\begin{tabular}{@{}lrrrr@{}}
\toprule
$R$ & Pruned (\%) & \shortstack{KL\\divergence$\downarrow$} & $\overline{\Delta}$ & Acc. (\%)\\
\midrule
9 (main) & 95.69 & 0.2005 & 8.187 & 100.0 \\
5 & 95.10 & 0.2127 & 7.942 & 100.0 \\
\bottomrule
\end{tabular}
\caption{Llama edge pruning on IOI-ABBA with nine and five available
roles. Pruning counts the stored edges: 66{,}296 of 69{,}285 for nine roles
and 41{,}312 of 43{,}441 for five.}
\label{tab:abl-roles}
\end{minipage}\hfill
\begin{minipage}[t]{0.48\textwidth}
\vspace{0pt}
\centering\small
\setlength{\tabcolsep}{4pt}
\begin{tabular}{@{}lrrr@{}}
\toprule
Input & Pruned (\%) & KL$\downarrow$ & Acc. (\%) \\
\midrule
\multicolumn{4}{l}{\emph{GPT-2 / IOI-ABBA / node}} \\
Block 2 & 94.46 & 0.1102 & 100.0 \\
Embedding & 93.73 & 0.1056 & 100.0 \\
\addlinespace[2pt]
\multicolumn{4}{l}{\emph{Llama / IOI-BABA / node}} \\
Block 2 & 95.36 & 0.1790 & 100.0 \\
Embedding & 94.91 & 0.1957 & 100.0 \\
\addlinespace[2pt]
\multicolumn{4}{l}{\emph{GPT-2 / GP / edge}} \\
Block 2 & 88.57 & 0.1017 & 100.0 \\
Embedding & 88.17 & 0.0956 & 100.0 \\
\bottomrule
\end{tabular}
\caption{Router input ablation on the same test prompts within each pair. Pruning is token-weighted. Both inputs include normalized position.}
\label{tab:router-input}
\end{minipage}
\end{table*}

\subsection{Number of Available Roles}
\label{app:rolecount-ablation}

For Llama edge pruning on IOI-ABBA we reduce the number of available roles
from nine to five. Table~\ref{tab:abl-roles} compares the two runs. Five
roles give a similar
pruning rate and a higher KL divergence (0.2127 against 0.2005); both runs use all of
their roles and retain 100\% pairwise accuracy. Changing $R$ also changes
the number of stored role-specific edges, so the two percentages have
different denominators.

\subsection{Router Input}
\label{app:router-input}

We replace the clean block-two residual stream with the model's input
token embedding in 3 settings. Both routers receive the same normalized
position feature and use seed 1337. The embedding router achieves 100\%
pairwise accuracy and prunes 0.40--0.73 percentage points fewer pairs than
the block-two router (Table~\ref{tab:router-input}). KL is lower with
embeddings in 2 settings and higher in 1.

\onecolumn
\begingroup
\raggedbottom
\setlength{\intextsep}{4pt}
\setlength{\abovecaptionskip}{4pt}
\section{Exact Component Counts}
\label{app:component-counts}

Tables~\ref{tab:node-counts}--\ref{tab:edge-counts-llama} give the exact
counts underlying Tables~\ref{tab:paper-node} and~\ref{tab:paper-edge},
including closure inherited from parent masks for node pruning. Dividing a method's pruned
pairs by the total pairs in the same row gives its pruning rate for that
family. The Overall row gives the counts used to calculate the main-table rate.

\begin{table}[H]
\centering\footnotesize
\renewcommand{\arraystretch}{0.90}
\setlength{\tabcolsep}{3pt}
\begin{tabular}{@{}llrrrrr@{}}
\toprule
 &  & \multicolumn{4}{c}{Pruned pairs} &  \\
\cmidrule(lr){3-6}
Task & Family & Standard & Equal spacing & Human & \arap & Total pairs \\
\midrule
IOI-ABBA & Attention blocks & 17,074 & 63,486 & 85,716 & 88,592 & 102,444 \\
 & Attention heads & 828,089 & 1,052,624 & 1,159,915 & 1,157,876 & 1,229,328 \\
 & Attention neurons & 58,427,228 & 69,499,790 & 75,157,503 & 75,078,079 & 78,676,992 \\
 & MLP blocks & 0 & 47,950 & 86,944 & 84,659 & 102,444 \\
 & MLP hidden units & 260,634,610 & 248,860,360 & 300,685,468 & 299,212,418 & 314,707,968 \\
 & MLP output units & 50,812,224 & 55,849,582 & 72,808,492 & 71,611,754 & 78,676,992 \\
 & \emph{Overall} & 369,874,062 & 374,209,732 & 448,651,463 & 445,902,251 & 472,061,952 \\
\midrule
IOI-BABA & Attention blocks & 17,054 & 67,590 & 82,218 & 79,522 & 102,324 \\
 & Attention heads & 827,119 & 1,062,894 & 1,133,652 & 1,118,176 & 1,227,888 \\
 & Attention neurons & 58,520,801 & 70,782,640 & 74,417,058 & 73,262,508 & 78,584,832 \\
 & MLP blocks & 0 & 50,605 & 83,824 & 77,571 & 102,324 \\
 & MLP hidden units & 259,689,785 & 280,172,742 & 296,943,828 & 294,279,762 & 314,339,328 \\
 & MLP output units & 51,588,350 & 63,800,266 & 71,817,832 & 69,921,639 & 78,584,832 \\
 & \emph{Overall} & 369,798,936 & 414,755,648 & 443,178,718 & 437,463,909 & 471,508,992 \\
\midrule
GP & Attention blocks & 0 & 8,127 & -- & 6,967 & 13,848 \\
 & Attention heads & 116,554 & 144,937 & -- & 144,332 & 166,176 \\
 & Attention neurons & 8,495,748 & 9,706,587 & -- & 9,667,734 & 10,635,264 \\
 & MLP blocks & 1,154 & 8,554 & -- & 8,329 & 13,848 \\
 & MLP hidden units & 38,360,114 & 40,042,332 & -- & 40,137,497 & 42,541,056 \\
 & MLP output units & 8,082,616 & 9,348,824 & -- & 9,425,981 & 10,635,264 \\
 & \emph{Overall} & 54,938,478 & 59,097,743 & -- & 59,231,212 & 63,811,584 \\
\bottomrule
\end{tabular}
\caption{Pruned and total token--component pairs for GPT-2 small (seed 1337). Overall pools attention neurons, MLP hidden units, and MLP output units.}
\label{tab:node-counts}
\end{table}

\begin{table}[H]
\centering\footnotesize
\renewcommand{\arraystretch}{0.90}
\setlength{\tabcolsep}{3pt}
\begin{tabular}{@{}llrrrrr@{}}
\toprule
 &  & \multicolumn{4}{c}{Pruned pairs} &  \\
\cmidrule(lr){3-6}
Task & Family & Standard & Equal spacing & Human & \arap & Total pairs \\
\midrule
IOI-ABBA & Attention blocks & 25,221 & 113,006 & 124,012 & 116,977 & 134,512 \\
 & Attention heads & 3,463,684 & 4,124,579 & 4,208,884 & 4,142,148 & 4,304,384 \\
 & Attention neurons & 237,598,634 & 266,843,616 & 270,972,576 & 267,970,556 & 275,480,576 \\
 & MLP blocks & 0 & 87,533 & 114,512 & 107,811 & 134,512 \\
 & MLP hidden units & 987,587,104 & 1,022,967,777 & 1,062,905,804 & 1,054,840,648 & 1,101,922,304 \\
 & MLP output units & 214,555,047 & 249,163,780 & 261,852,076 & 257,758,070 & 275,480,576 \\
 & \emph{Overall} & 1,439,740,785 & 1,538,975,173 & 1,595,730,456 & 1,580,569,274 & 1,652,883,456 \\
\midrule
IOI-BABA & Attention blocks & 25,359 & 111,381 & 122,355 & 113,816 & 135,248 \\
 & Attention heads & 3,474,183 & 4,141,012 & 4,222,650 & 4,147,043 & 4,327,936 \\
 & Attention neurons & 239,490,396 & 268,085,513 & 272,186,962 & 268,912,970 & 276,987,904 \\
 & MLP blocks & 0 & 76,869 & 116,248 & 104,865 & 135,248 \\
 & MLP hidden units & 984,529,363 & 1,039,520,346 & 1,068,513,116 & 1,058,814,447 & 1,107,951,616 \\
 & MLP output units & 214,731,559 & 251,208,379 & 263,765,404 & 257,150,885 & 276,987,904 \\
 & \emph{Overall} & 1,438,751,318 & 1,558,814,238 & 1,604,465,482 & 1,584,878,302 & 1,661,927,424 \\
\midrule
GP & Attention blocks & 7,819 & 14,876 & -- & 14,525 & 17,872 \\
 & Attention heads & 508,235 & 547,474 & -- & 545,876 & 571,904 \\
 & Attention neurons & 33,771,378 & 35,475,126 & -- & 35,382,522 & 36,601,856 \\
 & MLP blocks & 6,702 & 14,206 & -- & 14,302 & 17,872 \\
 & MLP hidden units & 137,290,470 & 140,295,692 & -- & 140,693,154 & 146,407,424 \\
 & MLP output units & 31,951,785 & 34,173,812 & -- & 34,299,596 & 36,601,856 \\
 & \emph{Overall} & 203,013,633 & 209,944,630 & -- & 210,375,272 & 219,611,136 \\
\bottomrule
\end{tabular}
\caption{Pruned and total token--component pairs for Llama-3.2-1B (seed 1337). Overall pools attention neurons, MLP hidden units, and MLP output units.}
\label{tab:node-counts-llama}
\end{table}

\clearpage
\begin{table}[H]
\centering\footnotesize
\renewcommand{\arraystretch}{0.90}
\setlength{\tabcolsep}{3pt}
\begin{tabular}{@{}llrrrrr@{}}
\toprule
 &  & \multicolumn{4}{c}{Pruned pairs} &  \\
\cmidrule(lr){3-6}
Task & Family & Standard & Equal spacing & Human & \arap & Total pairs \\
\midrule
IOI-ABBA & Query edges & 10,457,825 & 11,148,216 & 11,274,255 & 11,175,825 & 11,422,506 \\
 & Key edges & 10,355,381 & 10,457,825 & 10,637,102 & 10,500,510 & 11,422,506 \\
 & Value edges & 9,757,791 & 9,749,254 & 10,133,419 & 9,698,032 & 11,422,506 \\
 & MLP edges & 1,707,400 & 2,250,914 & 2,547,750 & 2,379,822 & 2,731,840 \\
 & Output edges & 273,184 & 489,714 & 494,720 & 468,540 & 512,220 \\
 & \emph{Overall} & 32,551,581 & 34,095,923 & 35,087,246 & 34,222,729 & 37,511,578 \\
\midrule
IOI-BABA & Query edges & 10,351,778 & 11,130,233 & 11,296,124 & 11,153,028 & 11,528,504 \\
 & Key edges & 10,564,953 & 10,385,886 & 10,530,845 & 10,599,061 & 11,528,504 \\
 & Value edges & 9,840,158 & 9,720,780 & 9,891,320 & 9,823,104 & 11,528,504 \\
 & MLP edges & 1,824,778 & 2,166,532 & 2,445,167 & 2,343,392 & 2,686,005 \\
 & Output edges & 247,283 & 479,245 & 492,120 & 451,697 & 511,620 \\
 & \emph{Overall} & 32,828,950 & 33,882,676 & 34,655,576 & 34,370,282 & 37,783,137 \\
\midrule
GP & Query edges & 1,138,998 & 1,144,879 & -- & 1,159,115 & 1,187,466 \\
 & Key edges & 1,121,688 & 1,126,304 & -- & 1,133,228 & 1,187,466 \\
 & Value edges & 883,964 & 883,964 & -- & 895,504 & 1,187,466 \\
 & MLP edges & 293,116 & 355,928 & -- & 359,222 & 441,982 \\
 & Output edges & 36,928 & 55,968 & -- & 55,930 & 63,470 \\
 & \emph{Overall} & 3,474,694 & 3,567,043 & -- & 3,602,999 & 4,067,850 \\
\bottomrule
\end{tabular}
\caption{Pruned and total token--edge pairs for GPT-2 small (seed 1337). Overall sums all five edge families.}
\label{tab:edge-counts}
\end{table}

\begin{table}[H]
\centering\footnotesize
\renewcommand{\arraystretch}{0.90}
\setlength{\tabcolsep}{3pt}
\begin{tabular}{@{}llrrrrr@{}}
\toprule
 &  & \multicolumn{4}{c}{Pruned pairs} &  \\
\cmidrule(lr){3-6}
Task & Family & Standard & Equal spacing & Human & \arap & Total pairs \\
\midrule
IOI-ABBA & Query edges & 43,867,166 & 45,396,511 & 46,092,988 & 45,506,473 & 46,693,248 \\
 & Key edges & 43,942,640 & 43,062,110 & 44,185,834 & 43,992,956 & 46,693,248 \\
 & Value edges & 41,963,544 & 40,797,890 & 42,449,932 & 42,089,334 & 46,693,248 \\
 & MLP edges & 3,740,156 & 5,095,625 & 5,951,361 & 5,537,334 & 6,507,536 \\
 & Output edges & 343,826 & 925,520 & 938,662 & 806,721 & 981,162 \\
 & \emph{Overall} & 133,857,332 & 135,277,656 & 139,618,777 & 137,932,818 & 147,568,442 \\
\midrule
IOI-BABA & Query edges & 44,825,352 & 46,363,657 & 47,294,982 & 46,167,775 & 47,951,520 \\
 & Key edges & 45,401,448 & 44,571,192 & 45,723,384 & 45,164,232 & 47,951,520 \\
 & Value edges & 43,503,720 & 42,182,088 & 43,834,128 & 42,309,168 & 47,951,520 \\
 & MLP edges & 4,159,752 & 5,370,363 & 6,361,501 & 5,710,467 & 6,947,040 \\
 & Output edges & 457,488 & 919,616 & 956,196 & 835,850 & 999,696 \\
 & \emph{Overall} & 138,347,760 & 139,406,916 & 144,170,191 & 140,187,492 & 151,801,296 \\
\midrule
GP & Query edges & 1,911,840 & 1,918,554 & -- & 1,914,656 & 1,935,738 \\
 & Key edges & 1,922,082 & 1,926,634 & -- & 1,924,358 & 1,935,738 \\
 & Value edges & 1,728,622 & 1,733,174 & -- & 1,738,864 & 1,935,738 \\
 & MLP edges & 316,364 & 387,278 & -- & 381,570 & 446,096 \\
 & Output edges & 61,452 & 72,236 & -- & 68,952 & 77,384 \\
 & \emph{Overall} & 5,940,360 & 6,037,876 & -- & 6,028,400 & 6,330,694 \\
\bottomrule
\end{tabular}
\caption{Pruned and total token--edge pairs for Llama-3.2-1B (seed 1337). Overall sums all five edge families.}
\label{tab:edge-counts-llama}
\end{table}

\endgroup
\twocolumn
\section{Analysis of Learned Roles: Details}
\label{app:role-validation}

Table~\ref{tab:role-validation} gives the per-circuit values summarized in
\S\ref{sec:analysis}. All evaluations use the final \arap circuits from the
main tables with the router and masks frozen. Each test set has 500 prompts for IOI or 100 for GP. The opening-phrase edits use the subset with eligible openings.

\paragraph{Retained mask by token.}
Let $\mathcal{C}_r$ be the role-specific components of role $r$: its
attention neurons, MLP hidden neurons, and MLP outputs for node pruning,
and its query, MLP, and output edges for edge pruning. Shared key and value
edges belong to no role and are excluded. With the deterministic masks of
the final checkpoint, a component is retained for role $r$ when its own
mask and, for node pruning, the masks of its containing head and block are
all open. The retained fraction of role $r$ is
\begin{equation}
k_r=\frac{\bigl|\{c\in\mathcal{C}_r : c \text{ retained}\}\bigr|}{|\mathcal{C}_r|},
\label{eq:retained-role}
\end{equation}
pooling the three families by their component counts. A token $t$ with
role $r_t$ receives $k_{r_t}$. For a set $S$ of tokens collected over all
test prompts, the mean retained percentage is
$100\cdot\frac{1}{|S|}\sum_{t\in S}k_{r_t}$. For IOI, we use three disjoint sets: the
tokens of the three name spans, the final token of each prompt, and all
remaining tokens; the BOS token is excluded throughout. The share reported
in Table~\ref{tab:kept-by-token} is
\begin{equation}
\frac{\sum_{t\in S_{\text{names}}\cup S_{\text{final}}}k_{r_t}}
     {\sum_{t\in S_{\text{names}}\cup S_{\text{final}}\cup S_{\text{other}}}k_{r_t}}.
\label{eq:retained-share}
\end{equation}
Names and the final token are 24.9--25.4\% of the non-BOS test tokens in
every circuit. For the final node-pruning checkpoints trained with human-defined roles we apply
the same definitions, with each token taking the retained fraction of its
labeled role; this gives shares of 94.6\% and 95.6\% for GPT-2 and 100.0\%
and 99.8\% for Llama on IOI-ABBA and IOI-BABA, respectively. Roles that
receive no test token do not enter any of these quantities.

For GP, we measure concentration at the closing question tag, including
the preceding comma: the tokens from the last comma through the end of
the prompt (e.g., \emph{,}, \emph{doesn}, \emph{'t}, or \emph{,},
\emph{is}). We sum $k_{r_t}$ over this set and divide by its sum over all
non-BOS tokens, as in Equation~\ref{eq:retained-share}. These endings occupy
28.1\% of tokens for both GPT-2 circuits and 29.3\% and 28.6\% for Llama
node and edge pruning. Their shares of the token-summed retained mask are
43.2\% and 27.2\% for GPT-2, and 64.7\% and 64.0\% for Llama, respectively.

\begin{table}[H]
\centering\small
\setlength{\tabcolsep}{3.5pt}
\begin{tabular}{@{}lllrrrr@{}}
\toprule
 & & & \multicolumn{3}{c}{Retained (\%) at} & \\
\cmidrule(lr){4-6}
Pruning & Model & Task & Names & Final & Other & Share \\
\midrule
Node & GPT-2 & IOI-ABBA & 22.1 & 14.5 & 1.1 & 85.5 \\
 &  & IOI-BABA & 28.4 & 15.2 & 1.9 & 81.6 \\
\addlinespace[2pt]
 & Llama & IOI-ABBA & 13.7 & 15.2 & 1.5 & 76.4 \\
 &  & IOI-BABA & 16.2 & 15.0 & 1.2 & 81.1 \\
\midrule
Edge & GPT-2 & IOI-ABBA & 7.0 & 13.8 & 3.3 & 46.5 \\
 &  & IOI-BABA & 14.2 & 20.6 & 2.2 & 70.2 \\
\addlinespace[2pt]
 & Llama & IOI-ABBA & 11.8 & 14.3 & 1.9 & 69.0 \\
 &  & IOI-BABA & 6.9 & 15.8 & 5.0 & 38.0 \\
\bottomrule
\end{tabular}
\caption{Mean percentage of the role-specific mask retained at name tokens,
at the final token, and at all other tokens, over all test prompts. Share
is the percentage of retained component--token pairs at the names and
final token, which together make up about 25\% of tokens.}
\label{tab:kept-by-token}
\end{table}

\paragraph{Prompt selection and edit locations.}
The name-substitution test uses all held-out prompts for each of the 12 final circuits:
500 per IOI configuration and 100 per GP configuration. Routers and masks
remain frozen, with dropout and routing noise disabled. For IOI, the
supplied span annotations locate the indirect-object name and the first
and repeated subject names (three name tokens per prompt). For GP, the
dataset template's \texttt{\{name\}} placeholder and inserted name define
its character span, which tokenizer offsets map to one name token. These
annotations locate and score edits only; they are not inputs to the router.

\paragraph{Name substitution.}
We generate three substitution variants per original prompt, sampling
replacement names from the task's name pool with deterministic seeds
based on the task, source example, and trial. Candidates must occupy one
token under the evaluated tokenizer. Replacements differ from all original
names, and distinct names receive distinct replacements. Every occurrence
is replaced consistently in both clean and corrupted prompts. For GP,
replacement names preserve the dataset's pronoun label; for IOI, the
answer and distractor names are updated. We verify that token counts and
all non-name token IDs are unchanged and that every name token changes.
All generated substitutions pass these checks, giving 1,500 variants per
IOI configuration and 300 per GP configuration.

For each substituted prompt we compare each name token's role with its
original role. We average over names, then over the three variants of each
source prompt, and finally over source prompts. Figure~\ref{fig:role-retention}
shows percentile intervals from 2,000 bootstrap resamples of source prompts
for each fixed circuit.

\paragraph{Unseen opening phrases.}
We replace the opening phrase of each eligible prompt in both its clean
and corrupted versions, keeping the suffix from the first name onward.
For IOI, “Then,” becomes “Moments later,” or “At that point,”
($+2$ tokens), “Afterwards,” becomes “Later,” ($-1$) or “A little
later,” ($+1$), and “After the lunch,” becomes “Following lunch,”
($-1$). For GP, “So” becomes “Well,” “Now,” “Also,”
“Actually,” or “Indeed,” ($+1$ each). These edits change both the
position of the names and their preceding context. The frozen router reads
the edited clean prompt and supplies assignments to the frozen masks.

Table~\ref{tab:opening-edits} pools one observation per source, replacement,
and circuit. Original KL uses the same source prompt once per corresponding
edit. We include all eligible edits, including those on which the full model chooses the distractor. Both KL values compare the pruned and full distributions on the same
input at the answer position. For role retention we compare each name's
assignment before and after the edit, pooling three name occurrences per
IOI edit and one per GP edit. The final token always retains its role
under both methods. Table~\ref{tab:opening-circuits} gives the per-circuit
breakdown.

\paragraph{Cross-prompt role agreement.}
For an item such as the first subject mention, let $n_r$ count the
original test prompts that assign it to role $r$ in a given circuit.
Over $N$ prompts, the percentage of distinct prompt pairs that assign
the item the same role is $100\sum_r n_r(n_r-1)/[N(N-1)]$.
This gives 124,750 pairs per IOI circuit and 4,950 per GP circuit.
We score the two subject mentions separately and average the 4
circuit scores for each dataset. The six IOI name-mention means are
83.6--93.1\% for \arap and 52.1--71.1\% for Equal spacing
(Table~\ref{tab:cross-prompt}). Some GPT-2 edge results are lower than
Equal spacing. A constant assignment scores 100\%, as Equal spacing
illustrates at the final token. On the original GP prompts, it also
assigns every name to the same bin.

\paragraph{Agreement with human roles.}
NMI is computed over all non-BOS test tokens between the learned
assignment and the human-defined IOI schema, normalizing by the mean of
the two partition entropies. To measure splitting, we count the distinct
learned roles assigned to tokens in the human schema's first-clause
remainder span in each prompt, then average over prompts. To measure
merging, we count the fraction of prompts in which the first indirect-object
and subject name tokens receive the same learned role. These comparisons
use schema labels only for evaluation.

\begin{table}[H]
\centering\small
\setlength{\tabcolsep}{3.5pt}
\begin{tabular}{@{}lllrr@{}}
\toprule
Pruning & Model & Task & Subst. (\%) & NMI \\
\midrule
Node & GPT-2 & IOI-ABBA & 100.0 & 0.566 \\
 &  & IOI-BABA & 100.0 & 0.528 \\
 &  & GP & 99.3 & -- \\
\addlinespace[2pt]
 & Llama & IOI-ABBA & 96.6 & 0.546 \\
 &  & IOI-BABA & 100.0 & 0.529 \\
 &  & GP & 100.0 & -- \\
\midrule
Edge & GPT-2 & IOI-ABBA & 62.5 & 0.556 \\
 &  & IOI-BABA & 52.7 & 0.413 \\
 &  & GP & 100.0 & -- \\
\addlinespace[2pt]
 & Llama & IOI-ABBA & 99.3 & 0.584 \\
 &  & IOI-BABA & 100.0 & 0.562 \\
 &  & GP & 100.0 & -- \\
\bottomrule
\end{tabular}
\caption{Per-circuit values for Figures~\ref{fig:role-retention} and~\ref{fig:role-agreement}:
percentage of name tokens keeping their role after name substitution, and NMI with the human-defined IOI roles. GP has
no supplied human schema.}
\label{tab:role-validation}
\end{table}

\subsection{Linguistic Grouping}
\label{app:linguistic-roles}

\paragraph{Evaluation set.}
We use the original, unedited test prompts from all 12 final circuits:
500 per IOI configuration and 100 per GP configuration. We read each
token's deterministic assignment from the frozen router. Unlike the edit
tests, this analysis makes no substitutions or changes to the prompt.

\paragraph{Annotation and token alignment.}
We manually categorize the finite vocabulary observed in the same test
prompts with a fixed word-to-category lookup, using these labels only for
analysis. Words are matched case-insensitively; inflected forms are kept
as separate entries rather than reduced to a common lemma. Lexical verbs include
\emph{gave}, \emph{give}, \emph{went}, and \emph{working}; auxiliaries and
copulas such as \emph{were}, \emph{can}, and \emph{is} are counted
separately. Ambiguous participial adjectives such as \emph{encouraging}
are excluded from the lexical-verb class. Name-span annotations take
precedence over word identity, avoiding confusion with names such as
\emph{Will}. Character offsets align complete words and punctuation with
model tokens. We extract words and punctuation from the prompt, then
find the overlapping token spans. A word is included only if it matches
one complete model token after stripping surrounding whitespace; we do
not choose a subtoken to represent a multi-token word. BOS and padding
are excluded. This excludes no
lexical verbs, commas, or periods in these evaluations. There are 13
distinct lexical verb forms per IOI configuration and 27--29 per GP
configuration; GP prompts contain commas but no periods.

\paragraph{Class concentration.}
For a class $c$, let $T_c$ contain its token occurrences across all test
prompts of one circuit. We report
\begin{equation}
M_c = 100\,\max_r
\frac{\sum_{t\in T_c}\mathbf{1}[r_t=r]}{|T_c|}.
\label{eq:class-concentration}
\end{equation}
The maximizing role is chosen separately for each class and circuit;
numeric role labels are never compared between circuits. Every occurrence
contributes one count, including repeated instances of the same verb.
Thus the percentage is weighted by verb occurrences within a circuit,
not by distinct word forms or equally weighted prompts. A majority means
$M_{\mathrm{verb}}>50\%$.
Table~\ref{tab:linguistic-roles} reports all configurations. Averaging
$M_{\mathrm{verb}}$ equally across the 12 configurations gives 66.2\%.
The one configuration without a verb majority is Llama node pruning on GP
(44.1\%). A large $M_c$ measures coverage of a class by one role, not
exclusivity: that role can also contain other classes.

\begin{table}[H]
\centering\small
\setlength{\tabcolsep}{3.5pt}
\begin{tabular}{@{}lllrrr@{}}
\toprule
Pruning & Model & Task & Verbs & Commas & Periods \\
\midrule
Node & GPT-2 & IOI-ABBA & 83.1 & 100.0 & 100.0 \\
 & & IOI-BABA & 92.1 & 100.0 & 100.0 \\
 & & GP & 50.9 & 100.0 & -- \\
\addlinespace[2pt]
 & Llama & IOI-ABBA & 66.4 & 70.6 & 53.0 \\
 & & IOI-BABA & 51.6 & 100.0 & 100.0 \\
 & & GP & 44.1 & 100.0 & -- \\
\midrule
Edge & GPT-2 & IOI-ABBA & 70.6 & 60.2 & 100.0 \\
 & & IOI-BABA & 66.3 & 62.2 & 87.9 \\
 & & GP & 84.8 & 100.0 & -- \\
\addlinespace[2pt]
 & Llama & IOI-ABBA & 64.8 & 90.3 & 88.8 \\
 & & IOI-BABA & 51.3 & 54.8 & 100.0 \\
 & & GP & 68.7 & 83.0 & -- \\
\bottomrule
\end{tabular}
\caption{Percentage of each class assigned to its most frequent learned
role, calculated separately within each circuit. Verbs are lexical verbs;
commas and periods are separate classes. Dashes indicate absence of the
class. Different columns need not refer to the same role.}
\label{tab:linguistic-roles}
\end{table}

\paragraph{Grouping across word forms.}
For the \emph{gave}/\emph{give} comparison, we separately count the
occurrences of each form assigned to every role in each IOI circuit. We
check whether both distributions put all their occurrences in the same
role, rather than merely comparing their most frequent roles. In each IOI circuit, both forms are assigned exclusively to
the same role, over 402--430 combined occurrences. This comparison is
across prompts: the two forms do not occur together in these templates.
It demonstrates a recurring grouping of distinct word forms, without
requiring all verbs to share a role. Similarly, a majority of each
punctuation symbol takes one role in every configuration where it occurs,
but commas and periods can occupy different roles.

\paragraph{Scope of the interpretation.}
These are descriptive findings from an exploratory analysis of the final
checkpoints. Replacing names, locations, and objects with placeholders
leaves 15 observed IOI templates per configuration; replacing GP names
leaves 27--29. Repeated occurrences therefore do not constitute evidence
from equally many independent sentence structures. Class concentration
does not distinguish lexical identity, context, and position, or establish
generalization to unseen vocabulary, templates, or training seeds. The
linguistic labels describe the resulting partitions; they are not targets
of the circuit discovery objective.

\begin{table*}[!tp]
\centering\small
\setlength{\tabcolsep}{3.5pt}
\begin{tabular}{@{}lrrrrrr@{}}
\toprule
 &  & \multicolumn{2}{c}{\arap KL} & \multicolumn{1}{c}{Edited acc.} & \multicolumn{2}{c}{Name roles retained (\%)} \\
\cmidrule(lr){3-4}\cmidrule(lr){6-7}
Task & Edits & Original & Edited & \arap (\%) & \arap & Equal spacing \\
\midrule
IOI-ABBA & 2,029 & 0.1633 & 0.1749 & 100.0 & 97.1 & 54.7 \\
IOI-BABA & 1,993 & 0.2397 & 0.2145 & 100.0 & 99.6 & 60.3 \\
GP & 2,000 & 0.1561 & 0.1987 & 100.0 & 100.0 & 36.5 \\
\bottomrule
\end{tabular}
\caption{Opening-phrase replacements pooled across both models and both pruning levels. \arap retains 5,912/6,087, 5,954/5,979, and 2,000/2,000 name roles on IOI-ABBA, IOI-BABA, and GP, respectively. Equal spacing retains 3,329/6,087, 3,607/5,979, and 730/2,000. KL and pairwise accuracy are for \arap.}
\label{tab:opening-edits}
\end{table*}

\begin{table*}[!tp]
\centering\small
\setlength{\tabcolsep}{3.5pt}
\begin{tabular}{@{}llrrrrr@{}}
\toprule
Task & Circuit & Sources & Edits & Original KL & Edited KL & Correct / edits \\
\midrule
IOI-ABBA & GPT-2 / node & 269 & 505 & 0.1050 & 0.1243 & 505 / 505 \\
 & GPT-2 / edge & 269 & 505 & 0.1508 & 0.1808 & 505 / 505 \\
 & Llama / node & 269 & 506 & 0.1863 & 0.1862 & 506 / 506 \\
 & Llama / edge & 276 & 513 & 0.2102 & 0.2077 & 513 / 513 \\
\midrule
IOI-BABA & GPT-2 / node & 265 & 493 & 0.1909 & 0.1639 & 493 / 493 \\
 & GPT-2 / edge & 265 & 493 & 0.2842 & 0.2189 & 493 / 493 \\
 & Llama / node & 255 & 488 & 0.2004 & 0.1959 & 488 / 488 \\
 & Llama / edge & 277 & 519 & 0.2809 & 0.2760 & 519 / 519 \\
\midrule
GP & GPT-2 / node & 100 & 500 & 0.1591 & 0.1977 & 500 / 500 \\
 & GPT-2 / edge & 100 & 500 & 0.1017 & 0.1084 & 500 / 500 \\
 & Llama / node & 100 & 500 & 0.1496 & 0.2094 & 500 / 500 \\
 & Llama / edge & 100 & 500 & 0.2140 & 0.2793 & 500 / 500 \\
\bottomrule
\end{tabular}
\caption{Frozen \arap circuits on unseen opening phrases. Sources is the number of eligible original prompts within each circuit. The final column gives edited pairwise accuracy as a count.}
\label{tab:opening-circuits}
\end{table*}

\begin{table*}[!tp]
\centering\small
\setlength{\tabcolsep}{4pt}
\begin{tabular}{@{}llrrrr@{}}
\toprule
Task & Circuit & IO or GP name & First subject & Repeated subject & Final token \\
\midrule
IOI-ABBA & GPT-2 / node & 100.0 / 67.8 & 100.0 / 57.1 & 100.0 / 58.4 & 100.0 / 100.0 \\
 & GPT-2 / edge & 75.6 / 67.8 & 38.3 / 57.1 & 73.1 / 58.4 & 100.0 / 100.0 \\
 & Llama / node & 96.8 / 70.6 & 97.6 / 58.5 & 92.7 / 55.9 & 69.4 / 100.0 \\
 & Llama / edge & 100.0 / 68.9 & 98.4 / 57.0 & 100.0 / 54.1 & 68.4 / 100.0 \\
 & \emph{Mean} & 93.1 / 68.8 & 83.6 / 57.4 & 91.4 / 56.7 & 84.5 / 100.0 \\
\midrule
IOI-BABA & GPT-2 / node & 100.0 / 61.7 & 100.0 / 67.1 & 100.0 / 53.6 & 100.0 / 100.0 \\
 & GPT-2 / edge & 54.9 / 61.7 & 46.2 / 67.1 & 56.1 / 53.6 & 100.0 / 100.0 \\
 & Llama / node & 100.0 / 72.0 & 100.0 / 76.3 & 100.0 / 50.4 & 72.3 / 100.0 \\
 & Llama / edge & 100.0 / 70.3 & 100.0 / 73.9 & 100.0 / 50.8 & 70.9 / 100.0 \\
 & \emph{Mean} & 88.7 / 66.4 & 86.5 / 71.1 & 89.0 / 52.1 & 85.8 / 100.0 \\
\midrule
GP & GPT-2 / node & 100.0 / 100.0 & -- & -- & 92.2 / 100.0 \\
 & GPT-2 / edge & 100.0 / 100.0 & -- & -- & 100.0 / 100.0 \\
 & Llama / node & 100.0 / 100.0 & -- & -- & 100.0 / 100.0 \\
 & Llama / edge & 100.0 / 100.0 & -- & -- & 92.2 / 100.0 \\
 & \emph{Mean} & 100.0 / 100.0 & -- & -- & 96.1 / 100.0 \\
\bottomrule
\end{tabular}
\caption{Cross-prompt agreement (\%) for \arap / Equal spacing. Each entry is the percentage of distinct prompt pairs assigning the indicated item the same role, computed within a circuit. The mean weights the 4 circuits equally. The subject columns refer to the first and repeated mentions of the same subject.}
\label{tab:cross-prompt}
\end{table*}

\end{document}